\documentclass{article}
\usepackage[final]{corl_2026}

\usepackage{amsmath,amsfonts,bm}

\def\eqref#1{equation~\ref{#1}}

\def\1{\bm{1}}

\DeclareMathAlphabet{\mathsfit}{\encodingdefault}{\sfdefault}{m}{sl}
\SetMathAlphabet{\mathsfit}{bold}{\encodingdefault}{\sfdefault}{bx}{n}

\usepackage{hyperref}
\usepackage{url}
\usepackage{titletoc}
\usepackage{array}
\usepackage{amsmath,amssymb,amsfonts}
\usepackage{algorithm}
\usepackage{graphicx}
\usepackage[skip=0pt,labelfont=bf]{caption}
\usepackage{textcomp}
\usepackage{multirow}
\usepackage{xargs}
\usepackage{algorithmicx}
\usepackage{algpseudocode}
\usepackage{outlines}
\usepackage{booktabs}
\usepackage{amsthm}
\newtheorem{lemma}{Lemma}
\newtheorem{theorem}{Theorem}
\theoremstyle{plain} 
\newtheorem{proposition}[theorem]{Proposition}

\theoremstyle{definition}

\theoremstyle{remark}

\makeatletter
\let\@oldmaketitle\@maketitle
\renewcommand{\@maketitle}{\@oldmaketitle
  \begin{center}
    \begin{minipage}{\textwidth}
    \begin{center}
    \includegraphics[width=0.9\textwidth]{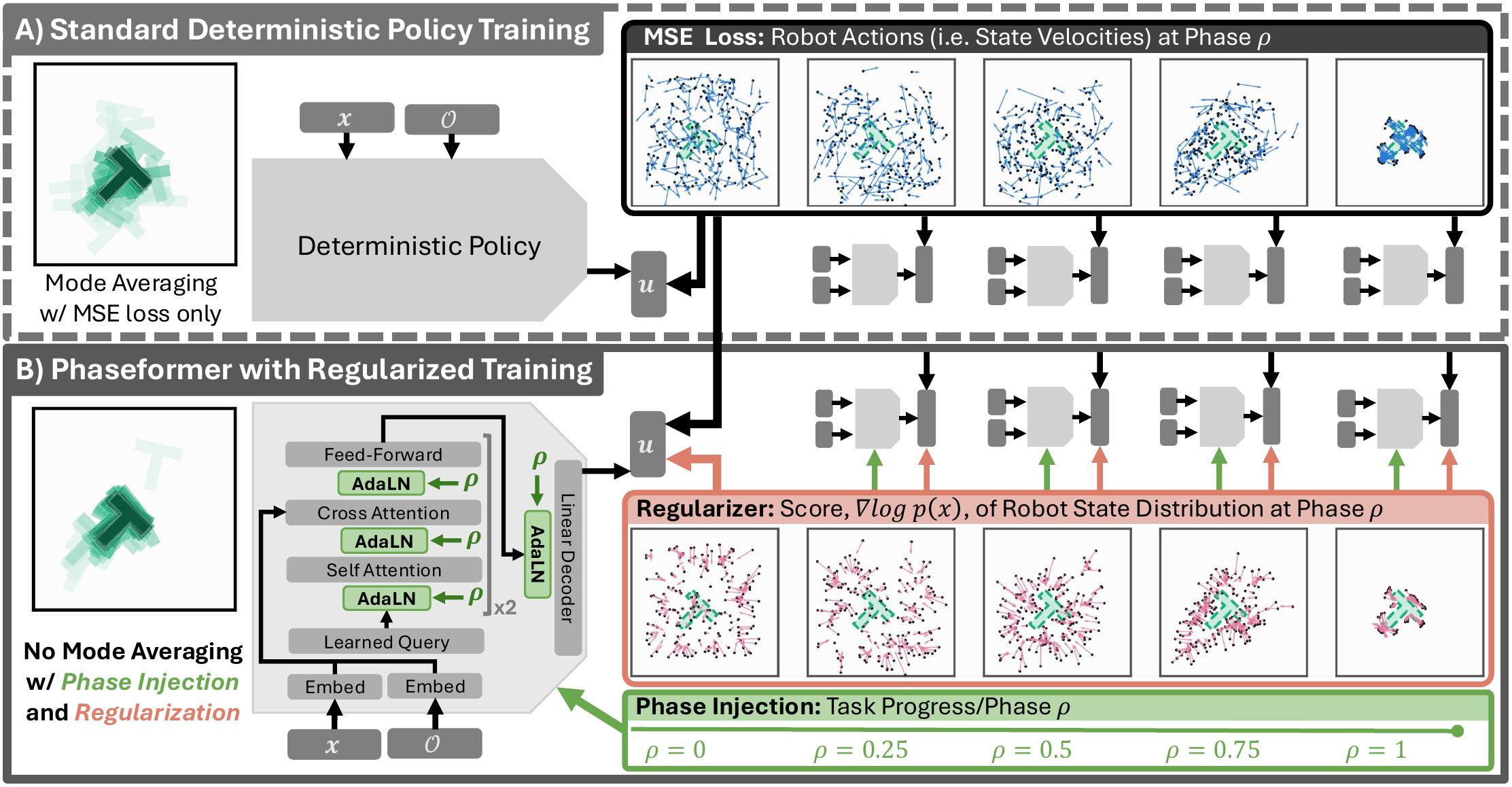} 
    \end{center}
    \end{minipage}
    \setcounter{figure}{0}
    \captionof{figure}{
    \textbf{Phaseformer is a deterministic behavior cloning policy that injects task progress $\rho$ through adaptive layer norms (AdaLN).} A) Without phase, a deterministic policy trained with a velocity MSE loss averages modes. B) Phaseformer uses no sampling or iterative computation: the variation in the demonstrated starts, phase conditioning and a score-based penalty prevent mode averaging at decision points.
    }
    \label{fig:big_picture}
  \end{center}
}
\makeatother

\title{Phaseformer: Minimum Requirements for Multimodal Behavior Cloning}

\author{
Joseph C. Liechty$^{1}$, Tucker Hermans$^{1,2}$
}

\begin{document}

\maketitle
\begingroup
\renewcommand{\thefootnote}{}
\footnotetext{\texttt{joe.liechty@utah.edu}}
\footnotetext{$^{1}$Kahlert School of Computing \& Robotics Center, University of Utah, Salt Lake City, UT 84112, USA.}
\footnotetext{$^{2}$NVIDIA, Seattle, WA 98103}
\endgroup

\begin{abstract}
Deterministic behavior cloning policies average the modes of multimodal demonstrations. The accepted remedies sample stochastic latent inputs during training, often combined with iterative computation. At inference however, many of these methods run deterministically. We ask what a deterministic policy minimally needs at training and inference. Reading flow matching as phase-conditioned behavior cloning on straight-line demonstrations, we show that a deterministic policy can send rollouts to different modes only through variation in its input before the split, that conditioning on task progress (phase) removes the temporal aliasing in its regression target, and that a score-based penalty pulls predictions toward the locally dominant mode where branches overlap. Phaseformer and a phase-conditioned MLP combine these with demonstrations whose start states vary, and use no latent variable, sampling or iterative computation. They are Pareto-optimal for ultra-low-latency CPU control, and in navigation, varied demonstration starts restore success where identical starts fail in every seed. See \url{https://joeliechty.github.io/phaseformer_site/}
\end{abstract}

\section{Introduction}
\label{sec:intro}
Behavior cloning in robotics has been shaped by the struggle against mode averaging, where policies average the actions of multimodal demonstrations resulting in collisions, stalls and  poor performance~\cite{florence_implicit_2022}. The converged upon solutions have evolved from fast, deterministic policies into heavily parameterized, iterative sampling methods that transform stochastic latent representations into robot actions~\cite{chi_diffusion_2024,zhao2023learning,black__0_2024}.

Diffusion policy (DP)~\cite{chi_diffusion_2024}, a breakthrough result, uses stochastic sampling and iterative compute to achieve multimodal action generation. Recent works have attempted to simplify policies in order to discover what the true minimum requirements are for multimodal behavior cloning. Pan et al.~\cite{pan2025muchado} attribute the success of generative policies to supervised iterative computation paired with stochasticity, rather than to multimodality. Their minimal iterative policy (MIP) adds noise to a two-step regression only during training. Action chunking transformer (ACT)~\cite{zhao2023learning} trains a conditional variational autoencoder (CVAE) but decodes the prior mean of its latent at test time. Streaming flow policy (SFP)~\cite{jiang_simplifying_nodate} trains on Gaussian tubes around each demonstrated action trajectory and sets their width to zero at test time, which its authors report costs no performance. 

We answer the question, \textit{what are the minimum requirements for robot policies to capture multimodal action flows?} by reading flow matching as phase-conditioned behavior cloning on straight-line demonstrations (Lemma~\ref{lem:fm-is-bc}) and asking which of its properties survive on real demonstrations (Sec.~\ref{sec:theory}). The answer sets the minimum requirements: \emph{a deterministic behavior cloning policy needs inputs that vary before each decision in a way the decision depends on, and the phase wherever states are revisited.} The first is necessary for any split (Lemma~\ref{lem:split}) and the second can be (Prop.~\ref{prop:phase-necessary}). With phase, the MSE optimum reproduces every demonstrated marginal even where demonstrations cross (Prop.~\ref{prop:marginals}): averaging velocities does not average the distribution. A score-based regularizer is an optional sharpener that pulls predictions toward the locally dominant branch (Thm.~\ref{thm:score}). Unlike SFP, we take the variation from the demonstrated starts rather than synthesizing it, and our clock runs over the whole task rather than restarting with each chunk, so the policy closes the loop at every step. Table~\ref{tab:methods} shows other behavior cloning policies compared with our policy designed around our proposed minimum requirements for multimodal behavior cloning. Our policy, \textbf{\emph{Phaseformer}}, is a lightweight transformer that injects phase through AdaLN which meets these requirements without iterative computation, making it a competitive, Pareto-optimal method for CPU-based tactile control.

\begin{table}[htbp]
\centering\footnotesize
\setlength{\tabcolsep}{4pt}
\begin{tabular}{@{}lllll@{}}
\toprule
 \textbf{Policy} & \textbf{Stochasticity in training} & \textbf{At test time} & \textbf{Clock} & \textbf{Feedback} \\
\midrule
DP~\cite{chi_diffusion_2024} & noised action chunks & samples noise; $K$ passes & denoising step & every $T_a$ steps \\
MIP~\cite{pan2025muchado} & noised input to 2nd step & deterministic; 2 passes & step index & every chunk \\
ACT~\cite{zhao2023learning} & CVAE latent $z$ & $z=0$; 1 pass & none & every step (ensembling) \\
SFP~\cite{jiang_simplifying_nodate} & tubes around demos ($\sigma_0$) & $\sigma_0=0$; 1 pass per action & time in chunk & every chunk \\
\textbf{Phaseformer} & \textbf{demonstrated starts }& \textbf{deterministic; 1 pass} & \textbf{task progress} $\rho$ & \textbf{every step} \\
\bottomrule
\end{tabular}
\caption{Where each policy's stochasticity enters. Only DP samples at test time; the others are deterministic maps of their inputs, so the input fixes the mode (Lemma~\ref{lem:split}(c)). Settings as published; App.~\ref{sec:training_details} lists ours.}
\label{tab:methods}
\end{table}
\section{Related Work}
\label{sec:related}
\paragraph{Behavior cloning} approximates the expert policy
$\pi^*(\mathbf{u}\mid\mathbf{x})$ with a learned policy $\pi_\phi$ by
supervising the conditional action distribution during offline
training~\cite{pomerleau1988alvinn}. The weights minimize
\begin{equation}\label{eq:bc}
  \phi^* = \arg\min_{\phi}\ \mathbb{E}_{(\mathbf{x},\mathbf{u})\sim\mathcal{D}}
  \big[\ell(\pi_\phi(\mathbf{x}),\mathbf{u})\big]
\end{equation}
over a dataset of state--action pairs
$\mathcal{D}=\{(\mathbf{x}_i,\mathbf{u}_i)\}_{i=1}^{N}$, with
$\ell(\pi_\phi(\mathbf{x}),\mathbf{u})=\|\pi_\phi(\mathbf{x})-\mathbf{u}\|^2$
for continuous actions. With the squared loss a deterministic $\pi_\phi$
learns only the conditional mean $\mathbb{E}[\mathbf{u}\mid\mathbf{x}]$.
Often $\mathbf{u}=\dot{\mathbf{x}}$~\cite{urain2024deep}.

\paragraph{Flow matching} transports samples between distributions $p_0$
and $p_1$ along a learned phase-dependent velocity field
$d\mathbf{x}/d\rho=v_\psi(\mathbf{x},\rho)$~\cite{lipman2023flow}.
Conditional flow matching (CFM) regresses $v_\psi$ onto the velocities of
straight paths between paired samples,
$\mathbf{x}_\rho=\rho\mathbf{x}_1+(1-\rho)\mathbf{x}_0$ with
$\rho\sim\mathcal{U}[0,1]$, whose velocity is
$\mathbf{x}_1-\mathbf{x}_0$. With independently drawn endpoints these
paths cross, so the learned average flow is curved and needs many
integration steps~\cite{tong2024improving,pooladian2023multisample}.
Pairing the endpoints by optimal transport (OT), in practice on each
minibatch, removes most crossings~\cite{tong2024improving}. With prior
$p_0=\mathcal{N}(0,I)$, data distribution $q$, and $\gamma^\star$ their
$W_2$-optimal coupling, the optimal transport conditional flow matching loss is
\begin{equation}\label{eq:otcfm}
  \mathcal{L}^{\mathrm{OT}}_{\mathrm{CFM}}(\psi) =
  \mathbb{E}_{\rho\sim\mathcal{U}[0,1],\,(\mathbf{x}_0,\mathbf{x}_1)\sim\gamma^\star}
  \big\|v_\psi(\mathbf{x}_\rho,\rho)-(\mathbf{x}_1-\mathbf{x}_0)\big\|^2 .
\end{equation}
Inference integrates the ODE, typically by forward Euler,
$\mathbf{x}_{\rho_{i+1}}=\mathbf{x}_{\rho_i}+\Delta\rho\,v_\psi(\mathbf{x}_{\rho_i},\rho_i)$~\cite{lipman2024flow}.
Figure~\ref{fig:big_picture} shows why the two frameworks look alike: the
demonstrated states at each phase form a distribution that evolves from
a start distribution to a multimodal goal distribution, and the same
picture could show the intermediate marginals of a flow.
\section{Flow Matching Principles that Apply to Behavior Cloning Generally}
\label{sec:theory}
\begin{figure}[htbp]
    \centering
    \includegraphics[width=0.9\linewidth]{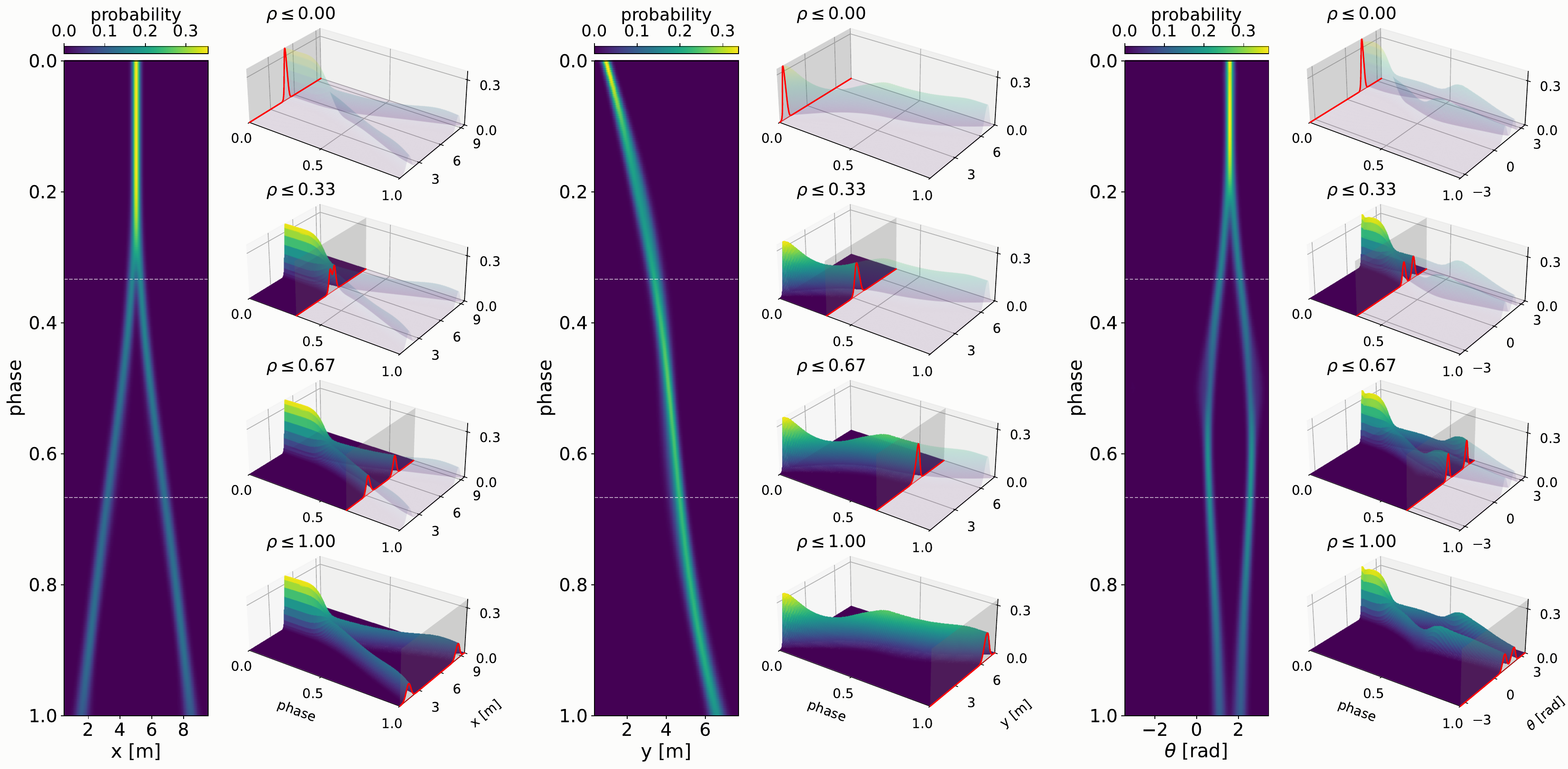}
    \caption{\textbf{Evolution of the Marginal Robot State Distributions} ($x$, $y$, and $\theta$) over phase for the single-start, dual-goal, dual-path demonstrations (scenario B). Snapshots at $\rho=0.0,0.33,0.67,1.0$ show the evolution between the endpoint distributions.}
    \label{fig:traj_snapshots}
\end{figure}

Our method is built on similarities between behavior cloning and flow matching. Consider Fig.~\ref{fig:traj_snapshots}, which shows a temporally evolving distribution of robot states $\mathbf{x} = [x~y~\theta]$ on the SE(2) manifold for a navigation scenario (B, Sec.~\ref{sec:experiments}). This distribution splits from a single start distribution into two paths, arriving at two distinct goal distributions. Visually, this evolution is ambiguous: it is impossible to distinguish whether this represents a series of intermediate distributions in a denoising flow, or a time-evolving distribution of robot states from demonstrated trajectories. In both frameworks, the states at any given phase/time form a distribution where the most optimal, or most likely, states possess the highest density. 

Despite this structural similarity, standard approaches to behavior cloning and flow matching diverge in execution. Flow matching conditions a deterministic network on an explicit phase variable and regresses onto the average velocity at each state and phase. Velocity-based behavior cloned policies typically attempt the same task without phase. On demonstrations that visit a state at different phases or whose branches cross, they average velocities across phases and modes, hence modern policies' dependence on stochastic latent representations or iterative compute \citep{chi_diffusion_2024,zhao2023learning}. Flow matching in this context is used as a multistep generative policy that denoises sampled robot actions, rather than being applied directly to predicting the flow of robot states in the demonstrated trajectories. Recognizing that flow matching is phase-conditioned behavior cloning on straight-line demonstrations provides a direct path to improve standard imitation learning.

We identify the properties that make it possible for a deterministic flow matching network to carry a unimodal start density to a multimodal target and show that each
survives when the synthetic straight paths of flow matching are replaced by
demonstrations. The two methods fit the same regression target: the
average velocity of a family of random paths at each state and phase.
Flow matching chooses the paths, as straight lines from a chosen start density
under a chosen coupling. Phase-conditioned behavior cloning receives them from the
expert: curved, obstacle-avoiding or driven through contact, and paired
by the expert's own choice of goal (\S\ref{app:setting},
Lemma~\ref{lem:fm-is-bc}). Properties of flow matching that use only the fact that
its training paths are random paths from a start density, and not that
they are straight, therefore hold for demonstrations as well. Three of
those properties become the ingredients of our method.
\begin{itemize}
  \item[\textbf{1.}] \textbf{Phase} (\S\ref{app:phase}). Flow matching conditions
  on the interpolation time. With phase as an input, the MSE optimum
  transports every demonstrated marginal, for curved and crossing
  demonstrations alike (Proposition~\ref{prop:marginals}). Without it,
  the optimum matches only the net flux and can overshoot or stall
  (Proposition~\ref{prop:phase-necessary}).
  \item[\textbf{2.}] \textbf{Input variation} (\S\ref{app:input}). Flow matching
  starts from a density, not a point. A deterministic rollout can send
  inputs to different modes only if they differ before the split
  (Lemma~\ref{lem:split}). A smooth policy that splits its starts
  between two modes leaves a band of undecided starts at least
  $g\,e^{-\int L}$ wide, so spreading the demonstrated starts lowers the
  mass in that band (Proposition~\ref{prop:bridge}).
  \item[\textbf{3.}] \textbf{Label conflict} (\S\ref{app:conflict}).
  Optimal transport conditional flow matching chooses a coupling whose paths do not cross, so no state
  receives conflicting velocity labels. Behavior cloning cannot re-pair the expert's
  demonstrations. Minimum-effort demonstrations in free space are the
  ideal case, in which behavior cloning coincides with optimal transport conditional flow matching and the conflict vanishes
  (Theorem~\ref{thm:ideal}). Where conflict remains, the score penalty
  moves the prediction toward the locally heavier branch
  (Theorem~\ref{thm:score}).
\end{itemize}
Our tasks are not the ideal case of Theorem~\ref{thm:ideal}, and no
other result assumes it. Table~\ref{tab:scope} lists what each result
assumes and which of our tasks satisfy it. All results concern
population optima over all functions of the policy input, or rollouts of
a given Lipschitz policy, not trained networks.

\begin{table}[htbp]
\centering
\footnotesize
\begin{tabular}{@{}>{\raggedright\arraybackslash}p{0.17\linewidth}>{\raggedright\arraybackslash}p{0.34\linewidth}>{\raggedright\arraybackslash}p{0.25\linewidth}cc@{}}
\toprule
\textbf{Result} & \textbf{What it says} & \textbf{Assumes} & \textbf{Nav.} & \textbf{Push-T} \\
\midrule
\multicolumn{5}{@{}l}{\emph{Phase}} \\
Eqs.~\ref{eq:decomp}--\ref{eq:conflict} & phase removes the aliasing $A$ from the loss & squared loss only & $\checkmark$ & $\checkmark$ \\
Proposition~\ref{prop:marginals} & with phase, rollouts of the optimum reproduce every marginal & $\dot{\mathbf{x}}=B(\mathbf{x})\mathbf{u}$; fixed observation; Lipschitz $\bar v$ & $\checkmark$ & $\times$ \\
Proposition~\ref{prop:phase-necessary} & without phase, rollouts can overshoot or stall & examples in $\mathbb{R}$ & -- & -- \\
\midrule
\multicolumn{5}{@{}l}{\emph{Input Variation}} \\
Lemma~\ref{lem:split}(a) & at a shared input, the target is the branch average & squared loss only & $\checkmark$ & $\checkmark$ \\
Lemma~\ref{lem:split}(c) & one input follows one branch & deterministic policy and environment & $\checkmark$ & $\checkmark$ \\
Eq.~\ref{eq:gronwall}, Lemma~\ref{lem:split}(b), Proposition~\ref{prop:bridge} & a smooth policy leaves a shell of undecided starts & Lipschitz in the robot state; same observations & $\checkmark$ & $\times$ \\
\midrule
\multicolumn{5}{@{}l}{\emph{Label Conflict}} \\
Theorem~\ref{thm:ideal} & minimum-effort demonstrations have no label conflict & (A1)--(A3) & $\times$ & $\times$ \\
Theorem~\ref{thm:score} & the score penalty moves the target toward the median & squared loss plus score penalty & $\checkmark$ & $\checkmark$ \\
\midrule
\multicolumn{5}{@{}l}{\emph{Link to flow matching}} \\
Lemma~\ref{lem:fm-is-bc} & flow matching is phase-conditioned behavior cloning & straight demonstrations & -- & -- \\
\bottomrule
\end{tabular}
\caption{What each result says and assumes, and whether our navigation
and Push-T tasks satisfy its assumptions. Every property has a result that
covers both tasks. The results that compare rollouts do not cover Push-T,
whose policy observes a block that the pusher moves through contact.
}
\label{tab:scope}
\end{table}
\section{Methods}\label{sec:methods}
We predict actions that are robot-state derivatives, $\mathbf{u}=\dot{\mathbf{x}}$, as is typical in robot control~\cite{khatib_unified_1987}. A diffusion or flow-matching policy carries $\mathcal{N}(\mathbf{0},\mathbf{I})$ to the action distribution over a synthetic time and samples its start at test time~\cite{chi_diffusion_2024,black__0_2024}. We instead let the demonstrations be the flow: the field lives in robot-state space, its time is task progress $\rho\in[0,1]$, and its start distribution $P_S$ is that of the demonstrated starts. Lemma~\ref{lem:fm-is-bc} (App.~\ref{app:setting}) justifies this: flow matching is phase-conditioned behavior cloning on straight-line demonstrations, so the properties of flow matching that do not rely on straight paths carry over to demonstrations. From $M$ demonstrations we build a phase-labeled dataset $\mathcal{D}_\rho=\{(\rho_j,\mathbf{x}_{\rho_j},\mathcal{O}_{\rho_j},\mathrm{d}\mathbf{x}_{\rho_j}/\mathrm{d}\rho)\}_{j=1}^M$ with $\rho_j\sim\mathcal{U}[0,1]$, which need not be optimal transport-paired, and train a policy, $\pi_\phi(\mathbf{x},\rho)$, with objective
\begin{equation}
    \phi^* = \arg\min_\phi\ \mathbb{E}_{(\rho,\mathbf{x},\mathcal{O},\mathbf{u}) \sim \mathcal{D}_\rho} \big\|\pi_\phi(\mathbf{x},\mathcal{O}, \rho) - \mathbf{u}\big\|^2 + \lambda\, \mathcal{L}_{reg}(\phi).
    \label{eq:bc_reg_loss_def}
\end{equation}

\textbf{Phase-Conditioned Deterministic Policy}\\
We define a \textit{phase-conditioned deterministic policy} as,
    $\mathbf{u} = \pi_\phi(\mathbf{x}, \mathcal{O}, \rho)$
where $\mathbf{u}$, $\mathbf{x}$, $\mathcal{O}$, and $\rho$ are robot actions (state derivatives) and states, observations, and task progress respectively.
We make $\rho$ a deterministic, monotonically increasing function (like the phase in flow matching) either as a linear clock with step $\Delta\rho$ or a monotone MLP task-progress estimator on the observation $\mathcal{O}$ with minimum increment $\varepsilon$, both clamped at 1:
   $ \rho_{new} =
    \begin{cases}
        \rho+\Delta\rho & \text{(Linear)}\\
        \max(\text{MLP}_{\text{TP}}(\mathcal{O}),\ \rho+\varepsilon) & \text{(MLP)}
    \end{cases}$

We present two architectural implementations of our policy, 1) an MLP that takes $\mathbf{x}$, $\mathcal{O}$, and $\rho$ as inputs and returns an action, $\mathbf{u}$, and 2) \emph{Phaseformer}, a transformer backbone that takes $\mathbf{x}$ and $\mathcal{O}$ and returns $\mathbf{u}$. Phaseformer injects $\rho$ into each block via Adaptive Layer Norms (AdaLN) \cite{peebles_scalable_2023}, essentially learning a different policy for each step of the task (Fig.~\ref{fig:big_picture}). 

\textbf{Score-Based Regularization}\\
We add a regularizer which by Theorem~\ref{thm:score} moves predictions from the average demonstrated velocity toward the median one along the score wherever demonstrations overlap:
\begin{equation}
\label{eq:score_loss_again}
\mathcal{L}_{reg}(\phi) = \mathbb{E}_{\rho,\,(\mathbf{x}_\rho,\mathbf{u}_\rho)\sim\mathcal{D}}
\Big|\big(\mathbf{u}_\rho - \pi_\phi(\mathbf{x}_\rho,\rho)\big)\cdot\nabla_{\mathbf{x}}\log\hat p_\rho(\mathbf{x}_\rho)\Big|
\end{equation}
The score is the closed-form gradient of a Gaussian KDE of the demonstrated robot states at each phase~\cite{fukunaga_estimation_1975,comaniciu_mean_2002} (App.~\ref{sec:score_kde}). Phase aligns the demonstrations over the whole task, so all of them contribute at every phase. SFP's stabilizing gain acts as a related score term on synthetic tubes.
\section{Experiments and Results}
\label{sec:experiments}
\begin{figure}[htbp]
     \centering
     \includegraphics[width=0.9\linewidth]{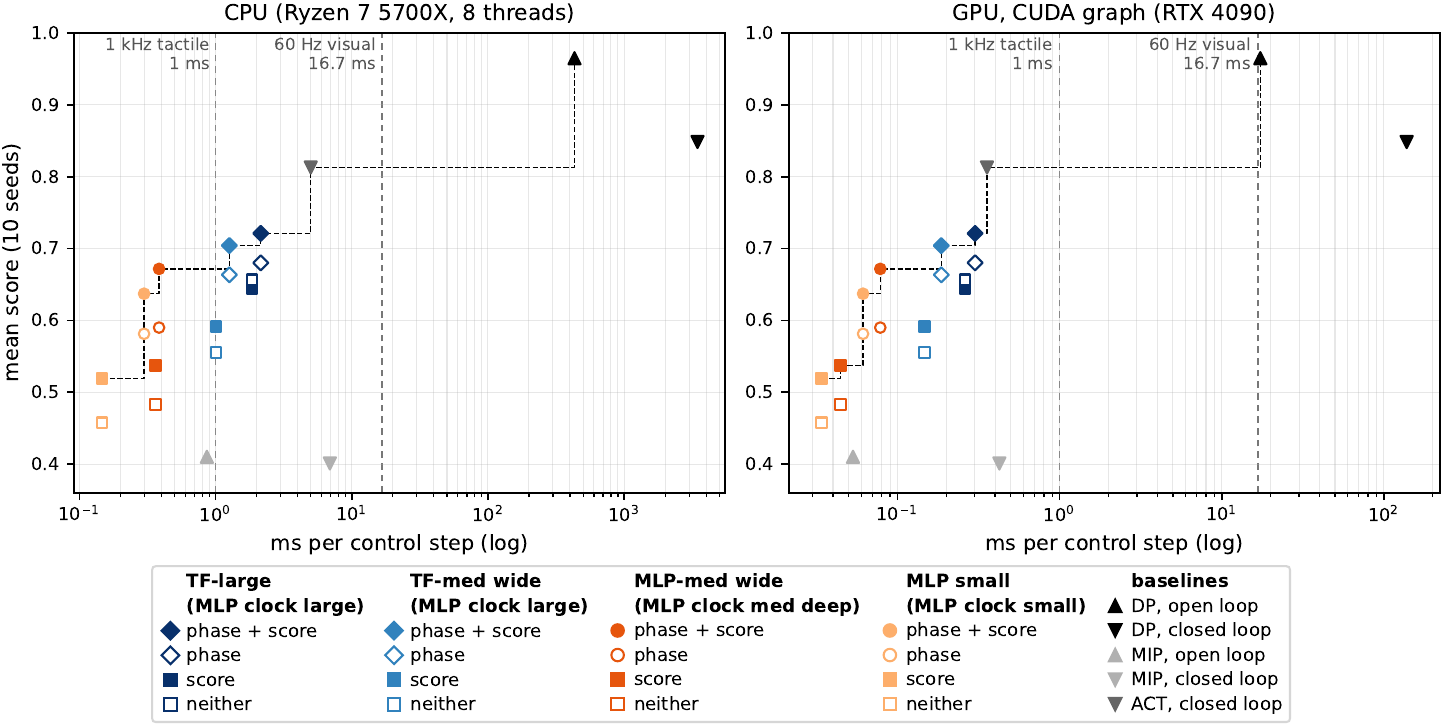}
     \caption{\textbf{Task Success Versus Inference Latency Pareto Frontier} for Push-T. Tactile \cite{massari2019tactile} and visual \cite{keipour2022visual} feedback control rates demarcated.}
     \label{fig:inference_pareto}
\end{figure}

We evaluate on two SE(2) tasks, \textbf{\emph{non-holonomic navigation}} and \textbf{\emph{in-plane manipulation}} (Push-T), against DP~\cite{chi_diffusion_2024}, ACT~\cite{zhao2023learning} and MIP~\cite{pan2025muchado} (Table~\ref{tab:methods}), with ten seeds of each baseline trained as reported in its original work and ten of each of our variants with and without phase and score (App.~\ref{sec:training_details}). For \textbf{\emph{Push-T}} we report score, final position and orientation error, and success rate (final coverage above 0.95). We also benchmark CPU and GPU latency (Fig.~\ref{fig:inference_pareto}).

\begin{figure}[htbp]
    \centering
    \includegraphics[width=0.9\linewidth]{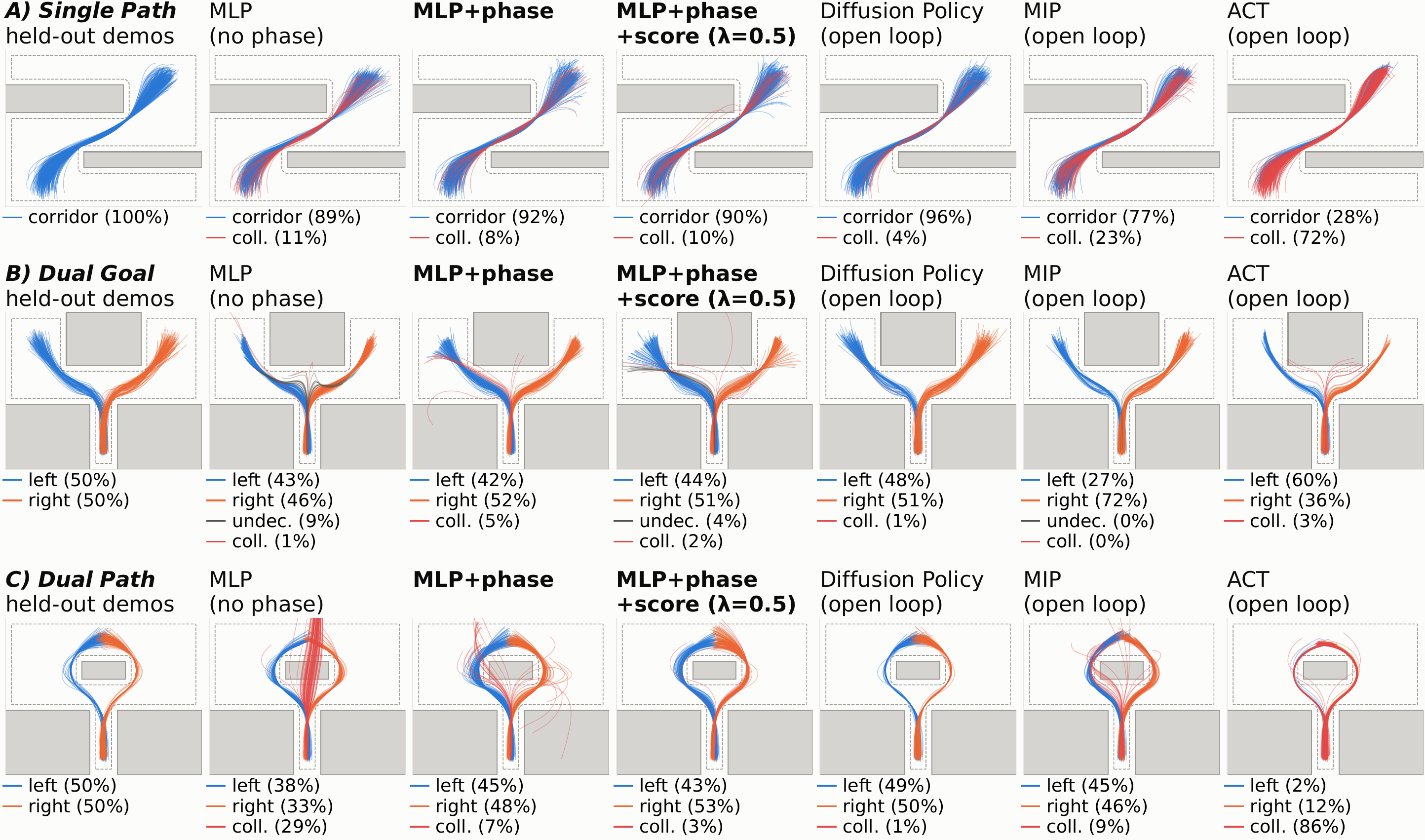}
    \caption{\textbf{Robot Navigation Demonstrations and Rollouts} (seed 0, 1024 held-out starts) of all policies.}
    \label{fig:qualitative_nav}
\end{figure}

\begin{figure}[htbp]
    \centering
    \includegraphics[width=\linewidth]{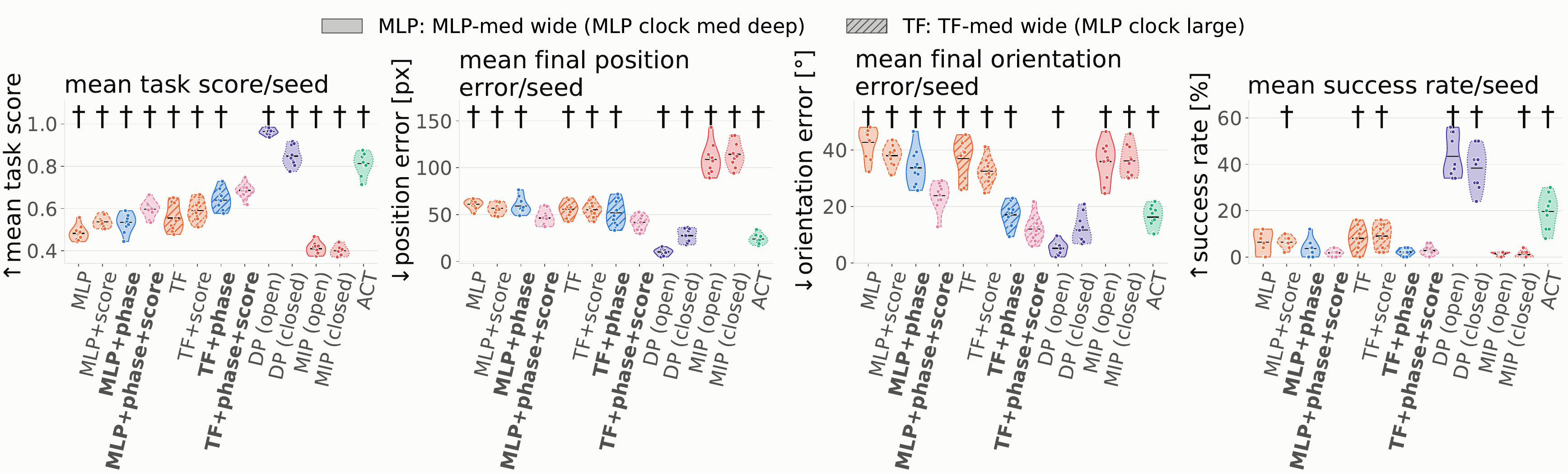}
    \caption{\textbf{Push-T Episode Performance and Final Object-Pose Accuracy}: mean score and final position error, orientation error, and success rate. Dots: 10 seeds; bar: mean. ACT runs closed loop. $\dagger$: $p < 0.05$ vs.\ TF+phase+score (Welch over seeds).}
    \label{fig:pusht_score_violin_results}
\end{figure}

\begin{figure}[htbp]
     \centering
     \includegraphics[width=0.9\linewidth]{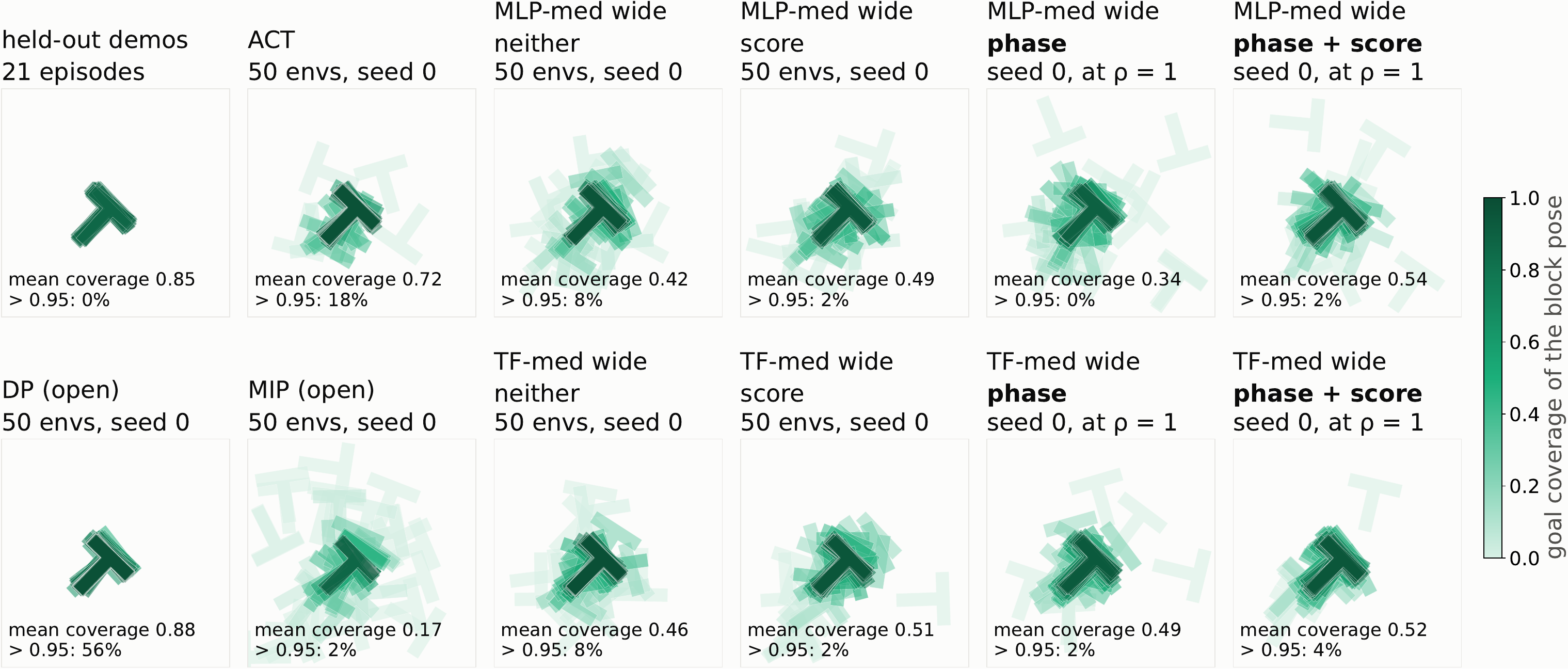}
     \caption{\textbf{Final Block Poses} for Push-T rollouts across 50 environments. Rollouts stop at $\rho=1$ for phase variants or 300 steps for all other variants.}
    \label{fig:qualitative_pusht}
\end{figure}

\textbf{Stochastic demonstration starts with phase injection and score regularization are sufficient to resolve mode averaging.}
In navigation rollouts for scenario C (Fig.~\ref{fig:qualitative_nav}), the deterministic no phase, no score policy hits the block in 29\% of time. Adding phase splits rollouts left (45\%) or right (48\%), cutting collisions to 7\%, and score cuts them to 3\%, near DP's 1\%. In Push-T rollouts, the phase variants of our deterministic policies have task scores that are consistently better than their respective non-phase variants (Fig.~\ref{fig:pusht_score_violin_results}). Phase injection and score regularization also reduce orientation errors in the Push-T rollouts (Figs.~\ref{fig:pusht_score_violin_results}~and~\ref{fig:qualitative_pusht}). Only open-loop DP has significantly lower orientation error than Phaseformer+score, which is not significantly different from closed-loop DP and is significantly better than ACT, MIP, and all of the other deterministic variants.

\begin{figure}
    \centering
    \includegraphics[width=\linewidth]{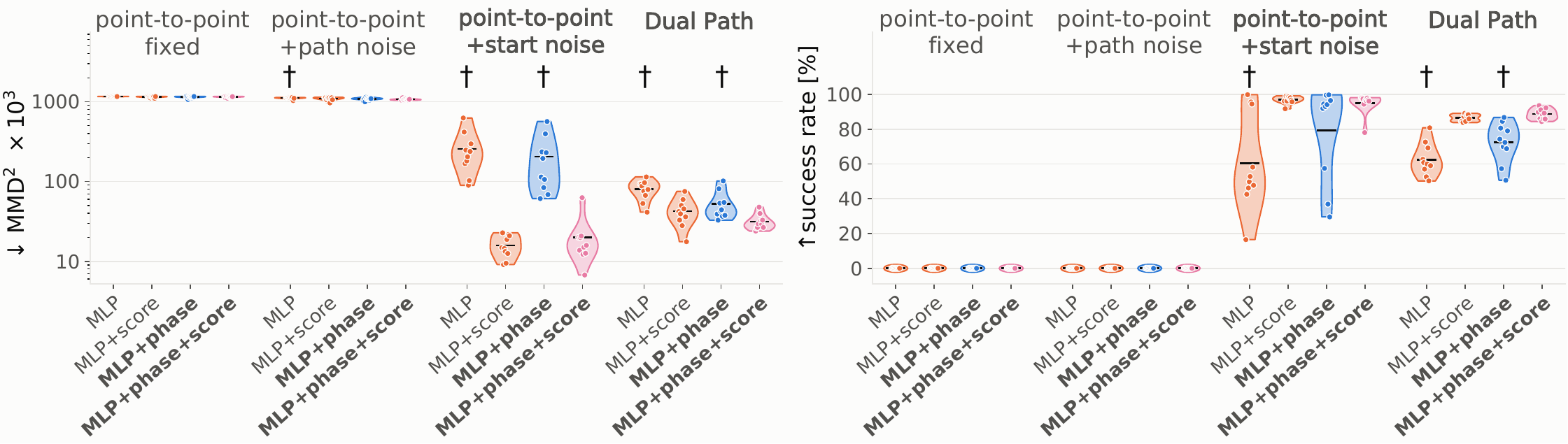}
    \caption{\textbf{Spread in the training starts, not variation along the path, allows deterministic policies to split between the two routes.} Four variations of our MLP policy are trained on demonstrations from four datasets that differ in one factor (named over each block). Dots: 10 seeds; Bar: mean. $\dagger$: $p < 0.05$ vs. MLP+phase+score (Welch over seeds).
    }
    \label{fig:p2p-violin}
\end{figure}

\textbf{Modes collapse under fully deterministic training data.} 
We rebuild the dual-path scenario (C) as deterministic point-to-point planning. The start pose $(5.0, 0.9, \pi/2)$ and the goal pose $(5.0, 7.0, \pi/2)$ are fixed, and the planner's path waypoints are not noised. The planner then returns exactly one trajectory per homotopy class: the $n = 1024$ demonstrations are 512 copies of the left path and 512 copies of the right path. We compare this set against three others: 1) \emph{+path noise} keeps the single start but restores C's waypoint noising ($\sigma = 0.3$~m), so the demonstrations spread along the middle of the path but share both endpoints; 2) \emph{+start noise} plans every demonstration from C's start distribution ($\sigma = 8$~cm, $0.05$~rad) to the same goal pose without waypoint noise; 3) \emph{dual path}, the original scenario, combines that start distribution with waypoint point noise. Each set trains the four MLP variants (MLP, MLP+score, MLP+phase and MLP+phase+score) over 10 seeds. We evaluate every policy two ways: from the single nominal start, where a deterministic policy drives one path per seed,  and from C's 1024 held-out starts (Fig.~\ref{fig:p2p-violin}). A rollout succeeds if it ends within 0.6~m of the goal without a collision. This replaces the $3\sigma_g$ criterion of App.~\ref{sec:training_details}, which gives zero tolerance for a fixed goal pose; all numbers in this section, including those for the original C, use the 0.6~m criterion.

With a shared start state, the MSE target at the fork is the branch average, so a deterministic policy follows one path. The score penalty vanishes where demonstrations coincide and cannot change this (Lemma~\ref{lem:split}(a),(c); Theorem~\ref{thm:score}(iii)). With a fixed start and 512 copies each of a left and right path, no MLP variant reaches the goal in any seed (Fig.~\ref{fig:p2p-violin}). This holds even with waypoint noise after the fork ($\rho \approx 0.15$; Lemma~\ref{lem:split}(c)). Varying the start of every demonstration (\emph{+start}) restores 60--97\% success across the four MLP variants (Fig.~\ref{fig:p2p-violin}).

\textbf{Score-regularized deterministic models with phase are Pareto optimal on both CPU and GPU (Fig.~\ref{fig:inference_pareto}).} Our deterministic Push-T policies are capable of operating closed-loop on a CPU at approximately the control rate needed for tactile control \cite{massari2019tactile,tidare2018evaluation} and are Pareto optimal. All of the Pareto-optimal policies that do not require iterative compute run closed-loop under the suggested control rate for visual control \cite{keipour2022visual} on CPU.
\section{Discussion and Conclusion}
\label{sec:disc}
ACT, SFP and MIP add stochasticity only in training (Table~\ref{tab:methods}), so at test time each follows the mode its input selects, as Phaseformer does; their encoders, tubes and second passes are ways to train and refine the state-action mapping, not to sample from it. Our results qualify Pan et al.~\cite{pan2025muchado}: on tasks that require multimodal action trajectories, neither iterative computation nor sampling at inference is needed, and the training stochasticity need not be synthetic, because varied demonstration starts supply it. A latent-variable policy must learn, at every input, a map from its latent onto all the modes demonstrated there. For example, at training ACT \citep{zhao2023learning} uses a CVAE to learn a mapping from a stochastic latent representation but then at inference decodes the prior mean of that latent, so the stochasticity enters only during training and then is not used later.  Instead, we add structure and simplify the learning objective by replacing the learned latent variable with measured task progress. Phaseformer obtains the same property as ACT without training a CVAE; it has no encoder, latent variable, or KL term, and the variation needed to assign starts to modes comes directly from the demonstrated start states and from temporal context. Sampling from a stochastic latent representation at inference, as in DP, remains necessary when the mode depends on nothing the policy observes, as in the single-start experiments (Lemma~\ref{lem:split}).

A second, largely orthogonal thread concerns whether a policy represents task progress at all. Dynamic Movement Primitives (DMPs) made an explicit phase variable, a canonical system that decays monotonically over one execution, the organizing structure of a long line of work in motor control \citep{ijspeert2002learning,ijspeert2013dynamical}. Their probabilistic relatives do not separate competing demonstrations on their own: a single ProMP is a unimodal Gaussian over basis-function weights \citep{paraschos2013probabilistic}, and GMR from a task-parameterized GMM returns a responsibility-weighted conditional mean \citep{calinon2016tutorial}, so multimodality was handled by fitting several primitives and selecting among them \citep[e.g.,][]{maeda2016probabilistic}, the same mechanism as mixture density networks~\citep{bishop_mixture_1994} and CVAEs~\citep{sohn_learning_2015}. Because these models were fit over low-dimensional state and phase had to be aligned across demonstrations of different speed, the lineage scaled poorly to high-dimensional sensory input, and the shift to reactive deep policies dropped phase indexing in part for this reason, reintroducing the temporal aliasing $A$ (Eq.~\ref{eq:conflict}) behind the phase-free failures of Proposition~\ref{prop:phase-necessary}. Diffusion and flow-matching policies restore a phase-like variable, but it indexes denoising rather than task progress (Table~\ref{tab:methods}; Sec.~\ref{sec:theory}). Phaseformer is closer to the DMP lineage, but in Push-T its phase comes from a learned monotone estimator (Sec.~\ref{sec:methods}; App.~\ref{sec:policy_details}), and it modulates a shared backbone via AdaLN rather than weighting a fixed kernel bank. Nor does Phaseformer select an explicit primitive: modes are resolved implicitly by phase-and-state conditioning (Proposition~\ref{prop:marginals}; Lemma~\ref{lem:split}(c)), with the score regularizer moving the policy toward the median demonstrated velocity where branches overlap (Theorem~\ref{thm:score}). Whether this implicit route is preferable to an explicit categorical one, rather than a less inspectable reparameterization of it, is a question these experiments do not settle.

\textbf{Limitations.} Phaseformer+score's low success rate on Push-T compared to ACT and DP stems mainly from final position error since success requires 95\% goal coverage, which a correctly oriented but incorrectly translated block misses. Our tasks are short-horizon and in SE(2), our policies need varied demonstration starts. Scaling to SE(3) will need longer horizons and better task-progress estimators. \textit{Within this scope, the minimum requirements for multimodal behavior cloning are inputs that vary before each decision and a clock}, with a score penalty as an optional sharpener; deterministic single-pass policies that meet them are a viable, low-latency alternative to multi-step diffusion and flow-matching policies.

\newpage
\section*{AI Use and Reproducibility}
\textbf{AI Use Disclosure Statement:}\\
In this work, we used generative AI tools to help: generate synthetic data sets, design and provide feedback on research methodology or experiments, implement methods, clean and reformat datasets, support qualitative and thematic data analysis, provide critical ingredients for proving mathematical claims, create and modify scientific figures, sourcing/searching for information, refine proofs, and edit a research paper to improve readability, identify relevant literature, and format references. We did not use generative AI tools to: propose or refine hypotheses, help develop theoretical models or conceptual frameworks, formulate mathematical claims, or interpret results. Assisting with translation was not applicable to this work. We have reviewed all AI-assisted work to ensure that authors received credit where due, that our claims were mathematically sound, and our results were accurate. We take responsibility for the final content of this work, including text, claims or artifacts produced with the aid of generative AI.

\textbf{Reproducibility Statement:}\\
All code is included in the supplemental materials and is available at the project page. 

\bibliography{references}

@article{gyongy1986mimicking,
  author  = {Gy{\"o}ngy, Istv{\'a}n},
  title   = {Mimicking the One-Dimensional Marginal Distributions of Processes Having an {I}t{\^o} Differential},
  journal = {Probability Theory and Related Fields},
  volume  = {71},
  number  = {4},
  pages   = {501--516},
  year    = {1986}
}

@inproceedings{liu2023flow,
  author    = {Liu, Xingchao and Gong, Chengyue and Liu, Qiang},
  title     = {Flow Straight and Fast: Learning to Generate and Transfer Data with Rectified Flow},
  booktitle = {International Conference on Learning Representations},
  year      = {2023}
}

@inproceedings{albergo2023building,
  author    = {Albergo, Michael S. and Vanden-Eijnden, Eric},
  title     = {Building Normalizing Flows with Stochastic Interpolants},
  booktitle = {International Conference on Learning Representations},
  year      = {2023}
}

@article{albergo2025stochastic,
  author  = {Albergo, Michael and Boffi, Nicholas M. and Vanden-Eijnden, Eric},
  title   = {Stochastic Interpolants: A Unifying Framework for Flows and Diffusions},
  journal = {Journal of Machine Learning Research},
  volume  = {26},
  number  = {209},
  pages   = {1--80},
  year    = {2025}
}

@article{benamou2000computational,
  author  = {Benamou, Jean-David and Brenier, Yann},
  title   = {A Computational Fluid Mechanics Solution to the {M}onge--{K}antorovich Mass Transfer Problem},
  journal = {Numerische Mathematik},
  volume  = {84},
  number  = {3},
  pages   = {375--393},
  year    = {2000}
}

@article{mccann1997convexity,
  author  = {McCann, Robert J.},
  title   = {A Convexity Principle for Interacting Gases},
  journal = {Advances in Mathematics},
  volume  = {128},
  number  = {1},
  pages   = {153--179},
  year    = {1997}
}

@book{lavalle2006planning,
  author    = {LaValle, Steven M.},
  title     = {Planning Algorithms},
  publisher = {Cambridge University Press},
  year      = {2006}
}

@incollection{pomerleau1988alvinn,
  author    = {Pomerleau, Dean A.},
  title     = {{ALVINN}: An Autonomous Land Vehicle in a Neural Network},
  booktitle = {Advances in Neural Information Processing Systems},
  volume    = {1},
  publisher = {Morgan-Kaufmann},
  year      = {1988}
}

@article{urain2024deep,
  author  = {Urain, Julen and Mandlekar, Ajay and Du, Yilun and Shafiullah, Mahi and Xu, Danfei and Fragkiadaki, Katerina and Chalvatzaki, Georgia and Peters, Jan},
  title   = {Deep Generative Models in Robotics: A Survey on Learning from Multimodal Demonstrations},
  journal = {CoRR},
  volume  = {abs/2408.04380},
  year    = {2024}
}

@inproceedings{lipman2023flow,
  author    = {Lipman, Yaron and Chen, Ricky T. Q. and Ben-Hamu, Heli and Nickel, Maximilian and Le, Matt},
  title     = {Flow Matching for Generative Modeling},
  booktitle = {International Conference on Learning Representations},
  year      = {2023}
}

@article{tong2024improving,
  author  = {Tong, Alexander and Fatras, Kilian and Malkin, Nikolay and Huguet, Guillaume and Zhang, Yanlei and Rector-Brooks, Jarrid and Wolf, Guy and Bengio, Yoshua},
  title   = {Improving and Generalizing Flow-Based Generative Models with Minibatch Optimal Transport},
  journal = {Transactions on Machine Learning Research},
  pages   = {1--34},
  year    = {2024}
}

@inproceedings{pooladian2023multisample,
  author    = {Pooladian, Aram-Alexandre and Ben-Hamu, Heli and Lipman, Yaron and Tong, Alexander},
  title     = {Multisample Flow Matching: Straightening Flows with Minibatch Optimal Transport},
  booktitle = {International Conference on Machine Learning},
  pages     = {28131--28156},
  year      = {2023}
}

@misc{lipman2024flow,
  author = {Lipman, Yaron and Havasi, Marton and Holderrieth, Peter and Shaul, Neta and Le, Matt and Karrer, Brian and Chen, Ricky T. Q. and Lopez-Paz, David and Ben-Hamu, Heli and Gat, Itai},
  title  = {Flow Matching Guide and Code},
  note   = {arXiv:2412.06264},
  year   = {2024}
}

@misc{levine2018reinforcement,
  author = {Levine, Sergey},
  title  = {Reinforcement Learning and Control as Probabilistic Inference: Tutorial and Review},
  note   = {arXiv:1805.00909},
  year   = {2018}
}

@article{mikami2004monge,
  author  = {Mikami, Toshio},
  title   = {Monge's Problem with a Quadratic Cost by the Zero-Noise Limit of h-Path Processes},
  journal = {Probability Theory and Related Fields},
  volume  = {129},
  number  = {2},
  pages   = {245--260},
  year    = {2004}
}

@article{leonard2012schrodinger,
  author  = {L{\'e}onard, Christian},
  title   = {From the {S}chr{\"o}dinger Problem to the {M}onge--{K}antorovich Problem},
  journal = {Journal of Functional Analysis},
  volume  = {262},
  number  = {4},
  pages   = {1879--1920},
  year    = {2012}
}

@article{brenier1991polar,
  author  = {Brenier, Yann},
  title   = {Polar Factorization and Monotone Rearrangement of Vector-Valued Functions},
  journal = {Communications on Pure and Applied Mathematics},
  volume  = {44},
  number  = {4},
  pages   = {375--417},
  year    = {1991}
}

@book{villani2009optimal,
  author    = {Villani, C{\'e}dric},
  title     = {Optimal Transport: Old and New},
  series    = {Grundlehren der mathematischen Wissenschaften},
  volume    = {338},
  publisher = {Springer},
  year      = {2009}
}

@book{rockafellar1998variational,
  author    = {Rockafellar, R. Tyrrell and Wets, Roger J.-B.},
  title     = {Variational Analysis},
  series    = {Grundlehren der mathematischen Wissenschaften},
  volume    = {317},
  publisher = {Springer},
  year      = {1998}
}

@book{ambrosio2008gradient,
  author    = {Ambrosio, Luigi and Gigli, Nicola and Savar{\'e}, Giuseppe},
  title     = {Gradient Flows in Metric Spaces and in the Space of Probability Measures},
  series    = {Lectures in Mathematics ETH Z{\"u}rich},
  edition   = {Second},
  publisher = {Birkh{\"a}user},
  year      = {2008}
}

@article{mccann2001polar,
  author  = {McCann, Robert J.},
  title   = {Polar Factorization of Maps on {R}iemannian Manifolds},
  journal = {Geometric and Functional Analysis},
  volume  = {11},
  number  = {3},
  pages   = {589--608},
  year    = {2001}
}

@inproceedings{chen2024flow,
  author    = {Chen, Ricky T. Q. and Lipman, Yaron},
  title     = {Flow Matching on General Geometries},
  booktitle = {International Conference on Learning Representations},
  year      = {2024}
}

@inproceedings{ijspeert2002learning,

  title={Learning attractor landscapes for learning motor primitives},

  author={Ijspeert, Auke Jan and Nakanishi, Jun and Schaal, Stefan},

  booktitle={Advances in Neural Information Processing Systems},

  volume={15},

  year={2002}

}

@inproceedings{paraschos2013probabilistic,

  title={Probabilistic movement primitives},

  author={Paraschos, Alexandros and Daniel, Christian and Peters, Jan and Neumann, Gerhard},

  booktitle={Advances in Neural Information Processing Systems},

  volume={26},

  year={2013}

}

@article{calinon2016tutorial,

  title={A tutorial on task-parameterized movement learning and retrieval},

  author={Calinon, Sylvain},

  journal={Intelligent Service Robotics},

  volume={9},

  number={1},

  pages={1--29},

  year={2016}

}

@article{maeda2016probabilistic,
  author  = {Maeda, Guilherme J. and Neumann, Gerhard and Ewerton, Marco and Lioutikov, Rudolf and Kroemer, Oliver and Peters, Jan},
  title   = {Probabilistic movement primitives for coordination of multiple human--robot collaborative tasks},
  journal = {Autonomous Robots},
  year    = {2017},
  volume  = {41},
  number  = {3},
  pages   = {593--612},
  doi     = {10.1007/s10514-016-9556-2}
}

@article{chacon2011asymptotics,
  title   = {Asymptotics for general multivariate kernel density derivative estimators},
  author  = {Chac{\'o}n, Jos{\'e} E. and Duong, Tarn and Wand, M. P.},
  journal = {Statistica Sinica},
  volume  = {21},
  number  = {2},
  pages   = {807--840},
  year    = {2011}
}

@article{keipour2022visual,
  title={Visual Servoing Approach to Autonomous UAV Landing on a Moving Vehicle},
  author={Keipour, Ali and Pereira, Guilherme A. S. and Bonatti, Rogerio and others},
  journal={Sensors},
  volume={22},
  number={17},
  pages={6549},
  year={2022},
  publisher={MDPI},
  doi={10.3390/s22176549}
}

@article{massari2019tactile,
  title={Tactile Sensing and Control of Robotic Manipulator Integrating Fiber Bragg Grating Strain-Sensor},
  author={Massari, Luca and Oddo, Calogero Maria and Sinibaldi, Edoardo and others},
  journal={Frontiers in Neurorobotics},
  volume={13},
  pages={8},
  year={2019},
  publisher={Frontiers Media SA},
  doi={10.3389/fnbot.2019.00008}
}

@inproceedings{tidare2018evaluation,
  title={Evaluation of Closed-loop Feedback System Delay},
  author={Tidare, Jens and {\AA}strand, Erik and Ekstr{\"o}m, Mikael},
  booktitle={Proceedings of the 11th International Joint Conference on Biomedical Engineering Systems and Technologies},
  pages={187--193},
  year={2018},
  publisher={SciTePress},
  doi={10.5220/0006598301870193}
}

@inproceedings{sohn_learning_2015,
  title={Learning Structured Output Representation using Deep Conditional Generative Models},
  author={Sohn, Kihyuk and Lee, Honglak and Yan, Xinchen},
  booktitle={Advances in Neural Information Processing Systems},
  volume={28},
  year={2015},
}

@inproceedings{zhao2023learning,
  title     = {Learning Fine-Grained Bimanual Manipulation with Low-Cost Hardware},
  author    = {Zhao, Tony Z. and Kumar, Vikash and Levine, Sergey and Finn, Chelsea},
  booktitle = {Robotics: Science and Systems XIX},
  year      = {2023},
  publisher = {Robotics: Science and Systems Foundation},
  doi       = {10.15607/rss.2023.xix.016}
}

@article{fukunaga_estimation_1975,
  title     = {The estimation of the gradient of a density function, with applications in pattern recognition},
  author    = {Fukunaga, Keinosuke and Hostetler, Larry D.},
  journal   = {IEEE Transactions on Information Theory},
  volume    = {21},
  number    = {1},
  pages     = {32--40},
  year      = {1975},
  publisher = {IEEE}
}

@article{comaniciu_mean_2002,
  title     = {Mean shift: A robust approach toward feature space analysis},
  author    = {Comaniciu, Dorin and Meer, Peter},
  journal   = {IEEE Transactions on Pattern Analysis and Machine Intelligence},
  volume    = {24},
  number    = {5},
  pages     = {603--619},
  year      = {2002},
  publisher = {IEEE}
}

@book{chirikjian_stochastic_2011,
  title     = {Stochastic Models, Information Theory, and Lie Groups, Volume 2: Analytic Methods and Modern Applications},
  author    = {Chirikjian, Gregory S.},
  year      = {2011},
  publisher = {Springer Science \& Business Media}
}

@article{pan2025muchado,
  title={Much Ado About Noising: Dispelling the Myths of Generative Robotic Control},
  author={Pan, Chaoyi and Anantharaman, Giri and Huang, Nai-Chieh and Jin, Claire and Pfrommer, Daniel and Yuan, Chenyang and Permenter, Frank and Qu, Guannan and Boffi, Nicholas and Shi, Guanya and Simchowitz, Max},
  journal={arXiv preprint arXiv:2512.01809},
  year={2025}
}

@article{pineda2022theseus,
  title   = {{Theseus: A Library for Differentiable Nonlinear Optimization}},
  author  = {Luis Pineda and Taosha Fan and Maurizio Monge and Shobha Venkataraman and Paloma Sodhi and Ricky TQ Chen and Joseph Ortiz and Daniel DeTone and Austin Wang and Stuart Anderson and Jing Dong and Brandon Amos and Mustafa Mukadam},
  journal = {Advances in Neural Information Processing Systems},
  year    = {2022}
}

@inproceedings{florence_implicit_2022,
  title={Implicit behavioral cloning},
  author={Florence, Pete and Lynch, Corey and Zeng, Andy and Ramirez, Oscar A and Wahid, Ayzaan and Downs, Laura and Wong, Adrian and Lee, Johnny and Mordatch, Igor and Tompson, Jonathan},
  booktitle={Conference on Robot Learning},
  pages={158--168},
  year={2022},
  organization={PMLR}
}

@inproceedings{peebles_scalable_2023,
  title={Scalable diffusion models with transformers},
  author={Peebles, William and Xie, Saining},
  booktitle={Proceedings of the IEEE/CVF International Conference on Computer Vision},
  pages={4199--4209},
  year={2023}
}

@article{parzen_estimation_1962,
	title = {On estimation of a probability density function and mode},
	volume = {33},
	number = {3},
	journal = {The annals of mathematical statistics},
	author = {Parzen, Emanuel},
	year = {1962},
	note = {Publisher: JSTOR},
	pages = {1065--1076},
}

@article{hutchinson_stochastic_1989,
	title = {A {Stochastic} {Estimator} of the {Trace} of the {Influence} {Matrix} for {Laplacian} {Smoothing} {Splines}},
	volume = {18},
	issn = {0361-0918},
	doi = {10.1080/03610918908812806},
	number = {3},
	urldate = {2026-01-19},
	journal = {Communications in Statistics - Simulation and Computation},
	author = {Hutchinson, M.F.},
	month = jan,
	year = {1989},
	note = {Publisher: Taylor \& Francis
\_eprint: https://doi.org/10.1080/03610918908812806},
	pages = {1059--1076},
}

@misc{grathwohl_ffjord_2018,
	title = {{FFJORD}: {Free}-form {Continuous} {Dynamics} for {Scalable} {Reversible} {Generative} {Models}},
	shorttitle = {{FFJORD}},
    doi = {10.48550/arXiv.1810.01367},
	urldate = {2026-01-19},
	publisher = {arXiv},
	author = {Grathwohl, Will and Chen, Ricky T. Q. and Bettencourt, Jesse and Sutskever, Ilya and Duvenaud, David},
	month = oct,
	year = {2018},
	note = {arXiv:1810.01367 [cs]},
}

@article{khatib_unified_1987,
	title = {A unified approach for motion and force control of robot manipulators: {The} operational space formulation},
	volume = {3},
	issn = {2374-8710},
	shorttitle = {A unified approach for motion and force control of robot manipulators},
	doi = {10.1109/JRA.1987.1087068},
	number = {1},
	urldate = {2026-01-19},
	journal = {IEEE Journal on Robotics and Automation},
	author = {Khatib, O.},
	month = feb,
	year = {1987},
	pages = {43--53},
}

@misc{bishop_mixture_1994,
	type = {Monograph},
	title = {Mixture density networks},
	copyright = {cc\_by\_nc\_nd\_4},
	language = {en-GB},
	urldate = {2026-01-19},
	author = {Bishop, Christopher M.},
	year = {1994},
	note = {Num Pages: 438543
Place: Birmingham
Publisher: Aston University},
}

@article{loftsgaarden_nonparametric_1965,
	title = {A {Nonparametric} {Estimate} of a {Multivariate} {Density} {Function}},
	volume = {36},
	issn = {0003-4851, 2168-8990},
	doi = {10.1214/aoms/1177700079},
	number = {3},
	urldate = {2026-01-19},
	journal = {The Annals of Mathematical Statistics},
	author = {Loftsgaarden, D. O. and Quesenberry, C. P.},
	month = jun,
	year = {1965},
	note = {Publisher: Institute of Mathematical Statistics},
	pages = {1049--1051},
}

@article{savitzky_smoothing_1964,
	title = {Smoothing and {Differentiation} of {Data} by {Simplified} {Least} {Squares} {Procedures}.},
	volume = {36},
	issn = {0003-2700, 1520-6882},
	doi = {10.1021/ac60214a047},
	language = {en},
	number = {8},
	urldate = {2026-01-19},
	journal = {Analytical Chemistry},
	author = {Savitzky, Abraham. and Golay, M. J. E.},
	month = jul,
	year = {1964},
	pages = {1627--1639},
}

@book{batchelor_introduction_2000,
	title = {An {Introduction} to {Fluid} {Dynamics}},
	isbn = {978-1-139-64346-7},
	language = {en},
	publisher = {Cambridge University Press},
	author = {Batchelor, G. K.},
	month = feb,
	year = {2000},
	note = {Google-Books-ID: aXQgAwAAQBAJ},
}

@article{ijspeert2013dynamical,
  title={Dynamical movement primitives: learning attractor models for motor behaviors},
  author={Ijspeert, Auke Jan and Nakanishi, Jun and Hoffmann, Heiko and Pastor, Peter and Schaal, Stefan},
  journal={Neural computation},
  volume={25},
  number={2},
  pages={328--373},
  year={2013},
  publisher={MIT Press One Rogers Street, Cambridge, MA 02142-1209, USA journals-info~…}
}

@InProceedings{huang_improving_2025,
  title = 	 {Improving Flow Matching by Aligning Flow Divergence},
  author =       {Huang, Yuhao and Transue, Taos and Wang, Shih-Hsin and Feldman, William M and Zhang, Hong and Wang, Bao},
  booktitle = 	 {Proceedings of the 42nd International Conference on Machine Learning},
  pages = 	 {25813--25834},
  year = 	 {2025},
  editor = 	 {Singh, Aarti and Fazel, Maryam and Hsu, Daniel and Lacoste-Julien, Simon and Berkenkamp, Felix and Maharaj, Tegan and Wagstaff, Kiri and Zhu, Jerry},
  volume = 	 {267},
  series = 	 {Proceedings of Machine Learning Research},
  month = 	 {13--19 Jul},
  publisher =    {PMLR}
}

@article{chi_diffusion_2024,
	title = {Diffusion policy: {Visuomotor} policy learning via action diffusion},
	issn = {0278-3649},
	shorttitle = {Diffusion policy},
	doi = {10.1177/02783649241273668},
	language = {EN},
	journal = {The International Journal of Robotics Research},
	author = {Chi, Cheng and Xu, Zhenjia and Feng, Siyuan and Cousineau, Eric and Du, Yilun and Burchfiel, Benjamin and Tedrake, Russ and Song, Shuran},
	month = oct,
	year = {2024},
	note = {Publisher: SAGE Publications Ltd STM},
	pages = {02783649241273668},
}

@ARTICLE{jiang_simplifying_nodate,
       author = {{Jiang}, Sunshine and {Fang}, Xiaolin and {Roy}, Nicholas and {Lozano-P{\'e}rez}, Tom{\'a}s and {Pack Kaelbling}, Leslie and {Ancha}, Siddharth},
        title = "{Streaming Flow Policy: Simplifying diffusion$/$flow-matching policies by treating action trajectories as flow trajectories}",
      journal = {arXiv e-prints},
         year = 2025,
        month = may,
          eid = {arXiv:2505.21851},
        pages = {arXiv:2505.21851},
          doi = {10.48550/arXiv.2505.21851},
archivePrefix = {arXiv},
       eprint = {2505.21851},
 primaryClass = {cs.RO},
}

@misc{black__0_2024,
	title = {Pi\$\_0\$: {A} {Vision}-{Language}-{Action} {Flow} {Model} for {General} {Robot} {Control}},
	shorttitle = {\$π\_0\$},
	doi = {10.48550/arXiv.2410.24164},
	language = {en},
	publisher = {arXiv},
	author = {Black, Kevin and Brown, Noah and Driess, Danny and Esmail, Adnan and Equi, Michael and Finn, Chelsea and Fusai, Niccolo and Groom, Lachy and Hausman, Karol and Ichter, Brian and Jakubczak, Szymon and Jones, Tim and Ke, Liyiming and Levine, Sergey and Li-Bell, Adrian and Mothukuri, Mohith and Nair, Suraj and Pertsch, Karl and Shi, Lucy Xiaoyang and Tanner, James and Vuong, Quan and Walling, Anna and Wang, Haohuan and Zhilinsky, Ury},
	month = nov,
	year = {2024},
	note = {arXiv:2410.24164 [cs]},
}

\newpage
\appendix
\section*{Appendices}
\addcontentsline{toc}{section}{Appendices}

\startcontents[appendices]

\textbf{Appendix Table of Contents}
\printcontents[appendices]{l}{1}{\setcounter{tocdepth}{2}}
\vspace{2em}
\hrule
\vspace{2em}

\section{Theory}
\label{app:theory}

\subsection{Setting: Demonstrations as Random Paths}
\label{app:setting}

\paragraph{Demonstrations.} We normalize time so that the phase
$\rho\in[0,1]$ indexes progress, and treat a demonstration as a random
path of robot states $(\mathbf{x}_\rho)_{\rho\in[0,1]}$ in $\mathbb{R}^d$
with $\mathbb{E}\int_0^1\|\dot{\mathbf{x}}_\rho\|^2\,d\rho<\infty$, start
distribution $P_S$ (the law of $\mathbf{x}_0$) and goal distribution
$P_G$ (the law of $\mathbf{x}_1$). Its marginal at phase $\rho$ is
$p_\rho$. Nothing is assumed about the shape of the paths or about how
starts are paired with goals. The action is the robot-state velocity,
$\mathbf{u}=\dot{\mathbf{x}}$, with one exception. The navigation robot is
a unicycle, a wheeled robot that can drive forward and turn but cannot
move sideways~\cite[Sec.~13.1.2]{lavalle2006planning}. Its state is the
planar pose $\mathbf{x}=(x,y,\theta)$, its action is the body twist
$\mathbf{u}=(v,\omega)$ of forward speed and turn rate, and
\begin{equation}\label{eq:unicycle}
  \dot x=v\cos\theta,\quad \dot y=v\sin\theta,\quad \dot\theta=\omega,
  \qquad\text{i.e.}\qquad
  \dot{\mathbf{x}}=B(\theta)\,\mathbf{u},\quad
  B(\theta)=\begin{pmatrix}\cos\theta&0\\ \sin\theta&0\\ 0&1\end{pmatrix}.
\end{equation}
The action then determines the state velocity without being equal to it;
\S\ref{app:scope} shows which results carry over.

\paragraph{Notation.} $\mathbb{E}[\cdot]$ averages over demonstrations,
and over $\rho\sim\mathcal{U}[0,1]$ when the phase is not fixed.
$\mathbb{E}[Y\mid Z=z]$, the conditional expectation, averages $Y$ over
the demonstrations whose value of $Z$ is $z$. $\Pr(E)$ is the
probability of an event $E$: the fraction of demonstrations, or of
rollouts, for which $E$ holds. $\mathcal{U}[a,b]$ and
$\mathcal{N}(m,\sigma^2)$ are the uniform and Gaussian distributions.
For a map $\mathcal{T}$ and a distribution $P$, $\mathcal{T}_\#P$ is the
distribution of $\mathcal{T}(\mathbf{x})$ when $\mathbf{x}\sim P$ (the
push-forward), so $P_G=\mathcal{T}_\#P_S$ says that applying
$\mathcal{T}$ to the starts gives the distribution of the goals. For a
set $S$, $\operatorname{dist}(\mathbf{x},S)$ is the distance from
$\mathbf{x}$ to the nearest point of $S$.

\paragraph{Observations.} The action is the derivative of the robot
state and of nothing else. The policy may also condition on an
observation $\mathcal{O}$ of the world, such as a goal or the pose of an
object, but the observation is not part of the state: the policy does
not predict its derivative, and the flow the policy defines moves only
the robot. Like phase, the observation is a conditioning input,
$\mathbf{u}=\pi_\phi(\mathbf{x},\mathcal{O},\rho)$, in the way a class
label or context conditions a flow-matching model. We write
$\mathcal{O}_\rho$ for the observation at phase $\rho$ along a
demonstration or rollout. In our tasks, the navigation policy has no
observation input, and the Push-T policy observes the block pose and
predicts the pusher's velocity (\S\ref{sec:methods}). How the
observation enters a result depends on what the result is about.
\begin{itemize}
  \item[--] \emph{Results about the loss} hold for any observation, with
  $(\mathbf{x}_\rho,\mathcal{O}_\rho,\rho)$ as the policy input.
  \item[--] \emph{Results about rollouts} compare robot states along
  rollouts that see the same observations. When the observation is a
  context $c$ fixed during an episode (a goal, a static map, an initial
  object pose), they all hold conditionally on $c$, for the
  demonstrations that share it. When the observation changes during an
  episode without depending on the robot's motion, the Lipschitz results
  of \S\ref{app:input} hold along each observation path, but
  Proposition~\ref{prop:marginals} does not extend in general, because
  the policy sees the current observation and not its path. When the
  robot changes what it observes, as when the pusher moves the Push-T
  block, nearby rollouts see different observations, and comparing them
  would need a model of how the world responds to the robot; the rollout
  results do not cover this case (Table~\ref{tab:scope}).
\end{itemize}
Unless stated otherwise, we work with a fixed context and drop it from
the notation. Variation of $c$ across demonstrations is then variation
in the policy input, and plays the same role as variation of the start
state in \S\ref{app:input}.

\paragraph{Regression targets and label conflict.} With phase as an
input, the squared-loss BC objective of Eq.~\ref{eq:bc} is
\begin{equation}\label{eq:lbc}
  \mathcal{L}_{\mathrm{BC}}(\phi) = \mathbb{E}_{\rho\sim\mathcal{U}[0,1]}\,
  \mathbb{E}\,\big\|\pi_\phi(\mathbf{x}_\rho,\rho)-\dot{\mathbf{x}}_\rho\big\|^2 .
\end{equation}
What its minimizer is depends on what the policy sees. Let $Z$ be a
policy input, such as $(\mathbf{x}_\rho,\rho)$, and let $Z'=h(Z)$ be the
input of a policy that sees less, such as $\mathbf{x}_\rho$ for a
phase-free policy. Write $m(Z)=\mathbb{E}[\dot{\mathbf{x}}_\rho\mid Z]$ and
$m'(Z')=\mathbb{E}[\dot{\mathbf{x}}_\rho\mid Z']$ for the average
demonstrated velocity given each input. For every policy $\pi'$ of $Z'$
with $\mathbb{E}\|\pi'(Z')\|^2<\infty$,
\begin{equation}\label{eq:general}
  \mathcal{L}_{\mathrm{BC}}(\pi') =
  \underbrace{\mathbb{E}\,\|\pi'(Z')-m'(Z')\|^2}_{\text{fit error}}
  +\underbrace{\mathbb{E}\,\|\dot{\mathbf{x}}_\rho-m(Z)\|^2}_{\text{irreducible given }Z}
  +\underbrace{\mathbb{E}\,\|m(Z)-m'(Z')\|^2}_{\text{cost of not seeing }Z}
\end{equation}
(App.~\ref{app:proof-setting}). With $Z'=Z$ the last term is zero.

With $Z=(\mathbf{x}_\rho,\rho)$, $m$ is
$\bar v(\mathbf{x},\rho)=\mathbb{E}[\dot{\mathbf{x}}_\rho\mid\mathbf{x}_\rho=\mathbf{x}]$,
the average demonstrated velocity at a state and phase. A phase-free
policy sees $Z'=\mathbf{x}_\rho$ with $\rho\sim\mathcal{U}[0,1]$ random,
and $m'$ is
$\bar v_{\mathrm{free}}(\mathbf{x})=\mathbb{E}[\dot{\mathbf{x}}_\rho\mid\mathbf{x}_\rho=\mathbf{x}]$.
When the $p_\rho$ have densities,
\begin{equation}\label{eq:vfree}
  \bar v_{\mathrm{free}}(\mathbf{x}) =
  \frac{\int_0^1 p_\rho(\mathbf{x})\,\bar v(\mathbf{x},\rho)\,d\rho}
       {\int_0^1 p_\rho(\mathbf{x})\,d\rho},
\end{equation}
so it mixes velocities from the different phases at which demonstrations
visit $\mathbf{x}$. Eq.~\ref{eq:general} then gives, for every
phase-conditioned policy $\pi$ and every phase-free policy $\pi'$ with
finite second moments,
\begin{align}
  \mathcal{L}_{\mathrm{BC}}(\pi) &= \mathbb{E}\,\big\|\pi(\mathbf{x}_\rho,\rho)-\bar v(\mathbf{x}_\rho,\rho)\big\|^2 + C,
  \label{eq:decomp}\\
  \mathcal{L}_{\mathrm{BC}}(\pi') &= \mathbb{E}\,\big\|\pi'(\mathbf{x}_\rho)-\bar v_{\mathrm{free}}(\mathbf{x}_\rho)\big\|^2 + C + A,
  \label{eq:decomp-free}
\end{align}
where
\begin{equation}\label{eq:conflict}
  C = \mathbb{E}\,\big\|\dot{\mathbf{x}}_\rho-\bar v(\mathbf{x}_\rho,\rho)\big\|^2,
  \qquad
  A = \mathbb{E}\,\big\|\bar v(\mathbf{x}_\rho,\rho)-\bar v_{\mathrm{free}}(\mathbf{x}_\rho)\big\|^2
\end{equation}
The optima are therefore $\bar v$ and $\bar v_{\mathrm{free}}$. We call
$C$ the \emph{label conflict}. It is positive exactly when, with
positive probability, demonstrations that pass through the same state at
the same phase do so with different velocities; no phase-conditioned
policy can then fit them all. We call $A$ the \emph{temporal aliasing}
that a phase-free policy adds by pooling phases; conditioning on phase
removes it. With an observation, take $Z=(\mathbf{x}_\rho,\mathcal{O}_\rho,\rho)$
for the phase-conditioned policy and $Z'=(\mathbf{x}_\rho,\mathcal{O}_\rho)$
for the phase-free one. The target becomes
$\bar v(\mathbf{x},o,\rho)=\mathbb{E}[\dot{\mathbf{x}}_\rho\mid\mathbf{x}_\rho=\mathbf{x},\mathcal{O}_\rho=o]$,
$C$ and $A$ are defined with these inputs, and
Eqs.~\ref{eq:decomp}--\ref{eq:conflict} follow from
Eq.~\ref{eq:general} in the same way. They therefore hold for both of
our tasks.

\paragraph{Rollouts.} A rollout of a policy $\pi$ solves
$d\mathbf{x}/d\rho=\pi(\mathbf{x},\rho)$, or
$d\mathbf{x}/d\rho=\pi(\mathbf{x},\mathcal{O}_\rho,\rho)$ along an
observation path, and $\Phi_{\rho_0\to\rho_1}$ denotes the map from its
robot state at $\rho_0$ to its robot state at $\rho_1$. We call $\pi$
\emph{$L(\rho)$-Lipschitz} if
$\|\pi(\mathbf{x},\rho)-\pi(\mathbf{y},\rho)\|\le L(\rho)\,\|\mathbf{x}-\mathbf{y}\|$
for all $\mathbf{x},\mathbf{y}$ and $\rho$, at every fixed observation
when the policy has one. Thus $L(\rho)$ bounds how sharply the commanded
velocity can change between nearby robot states at phase $\rho$; it is
unrelated to the losses $\mathcal{L}$.

\paragraph{Flow matching is phase-conditioned BC on straight
demonstrations.} CFM with a coupling $\gamma$ of $P_S$ and $P_G$
regresses onto the velocity of the straight path between paired
endpoints,
\begin{equation}\label{eq:cfm}
  \mathcal{L}^{\gamma}_{\mathrm{CFM}}(\phi) =
  \mathbb{E}_{\rho\sim\mathcal{U}[0,1],\,(\mathbf{x}_0,\mathbf{x}_1)\sim\gamma}
  \big\|\pi_\phi\big((1-\rho)\mathbf{x}_0+\rho\mathbf{x}_1,\rho\big)-(\mathbf{x}_1-\mathbf{x}_0)\big\|^2 ,
\end{equation}
and the $W_2$-optimal coupling $\gamma=\gamma^\star$ gives OT-CFM
(Eq.~\ref{eq:otcfm}, with $P_S$ and $P_G$ in place of
$\mathcal{N}(0,I)$ and $q$).

\begin{lemma}[Flow matching is phase-conditioned BC for any coupling]
\label{lem:fm-is-bc}
Let $\gamma$ be any coupling of $P_S$ and $P_G$, which have finite second
moments, and let the demonstrations be the straight paths
$\mathbf{x}_\rho=(1-\rho)\mathbf{x}_0+\rho\mathbf{x}_1$ with
$(\mathbf{x}_0,\mathbf{x}_1)\sim\gamma$.
\begin{itemize}
  \item[(a)] $\mathcal{L}_{\mathrm{BC}}(\phi)=\mathcal{L}^{\gamma}_{\mathrm{CFM}}(\phi)$
  for every policy with $\mathbb{E}\|\pi_\phi(\mathbf{x}_\rho,\rho)\|^2<\infty$.
  By Eq.~\ref{eq:decomp} both are minimized by $\bar v$, and their
  minimum is the label conflict $C_\gamma$ of these demonstrations.
  \item[(b)] Flow-matching inference, which integrates
  $d\mathbf{x}/d\rho=\pi_\phi(\mathbf{x},\rho)$ from $\mathbf{x}_0\sim P_S$,
  is the closed-loop rollout of the phase-conditioned policy; whenever
  the solution is unique, the two coincide.
  \item[(c)] Standard CFM (independent coupling) and OT-CFM
  ($\gamma=\gamma^\star$) are therefore both phase-conditioned BC. The
  converse fails: the single demonstration $\mathbf{x}_\rho=\sin(\pi\rho)$
  is BC data that no straight-line dataset produces.
\end{itemize}
\end{lemma}

Lemma~\ref{lem:fm-is-bc} is the inclusion FM $\subset$ BC. The rest of
this appendix goes the other way. It takes the properties that let FM's
deterministic network produce multimodal outputs and asks which of them
hold for demonstrations that are not straight. This is the interpolant
view of flow-based generative models: rectified flow~\cite{liu2023flow}
and stochastic interpolants~\cite{albergo2023building,albergo2025stochastic}
train on general, not necessarily straight, interpolation paths between
two distributions. We apply that view with the demonstrations as the
interpolant.

\subsection{Lever 1: Phase}
\label{app:phase}

\paragraph{Phase removes temporal aliasing, in any task.} A policy that
does not see phase must fit, at each input, the average of the
velocities demonstrated there at every phase, $\bar v_{\mathrm{free}}$
(Eq.~\ref{eq:vfree}). By Eqs.~\ref{eq:decomp}--\ref{eq:conflict},
conditioning on phase changes the regression target to $\bar v$ and
lowers the smallest achievable loss by exactly the aliasing $A$. This
uses only the squared loss, so it holds with an observation as well,
including Push-T. The next two results concern rollouts. They say what
the change of target does to the rollouts when the observation is fixed.

\begin{proposition}[With phase, the MSE optimum transports every
demonstrated marginal]\label{prop:marginals}
With no observation or a fixed one, let the demonstrations be any random
paths as in \S\ref{app:setting}, curved or crossing, with any pairing.
Then $p_\rho$ solves the
continuity equation $\partial_\rho p_\rho+\nabla\cdot(p_\rho\bar v)=0$.
If $\bar v$ is $L(\rho)$-Lipschitz with
$\int_{\rho_0}^{\rho_1}L(\rho)\,d\rho<\infty$ and
$\mathbb{E}\|\mathbf{x}_{\rho_0}\|<\infty$, rolling out $\bar v$ from
$\mathbf{x}_{\rho_0}\sim p_{\rho_0}$ reproduces $p_\rho$ for every
$\rho\in[\rho_0,\rho_1]$. The phase-free optimum satisfies only the
time-integrated identity $\nabla\cdot(\mu\,\bar v_{\mathrm{free}})=p_0-p_1$,
where $\mu=\int_0^1p_\rho\,d\rho$.
\end{proposition}

Proposition~\ref{prop:marginals} is the ODE analogue of Gy\"ongy's
mimicking theorem~\cite{gyongy1986mimicking}, which reproduces the
one-time marginals of an It\^o process by a Markov process with
conditionally averaged coefficients, and it is the marginal-preservation
property of rectified flow and stochastic
interpolants~\cite{liu2023flow,albergo2025stochastic}. What it means for
BC is that averaging velocities does not average the distribution.
Demonstrations move $p_\rho$ only through $\bar v$, so the
phase-conditioned optimum reroutes crossing demonstrations instead of
collapsing them, even though $C>0$ wherever they cross.
Figure~\ref{fig:rerouting} shows a closed-form example with conflicting
labels at every state (App.~\ref{app:proof-marginals}). Without phase,
$\bar v_{\mathrm{free}}$ matches only the net flux $p_0-p_1$, which can
be far from the demonstrated motion.

\begin{proposition}[Phase can be necessary]\label{prop:phase-necessary}
There are demonstrations in $\mathbb{R}$, with $P_S$ absolutely
continuous, whose phase-conditioned optimum fits every demonstration
($C=0$) and whose rollouts reproduce every $p_\rho$, while every
phase-free policy has $\mathcal{L}_{\mathrm{BC}}>0$ and the rollouts of
$\bar v_{\mathrm{free}}$ fail in one of two ways.
\begin{itemize}
  \item[(a)] \textbf{Overshoot.} Let
  $P_S=\tfrac12\,\mathcal{U}[-\delta,\delta]+\tfrac12\,\mathcal{U}[1-\delta,1+\delta]$
  with $0<\delta<\tfrac12$, and let the demonstrations be straight,
  $\mathbf{x}_\rho=\mathbf{x}_0+\rho\,(\mathcal{T}(\mathbf{x}_0)-\mathbf{x}_0)$,
  with $\mathcal{T}(a)=a+2$ on the first block and $a+4$ on the second.
  The rollouts of $\bar v_{\mathrm{free}}$ overshoot the goal of every
  demonstration in the first group, undershoot the goal of every
  demonstration in the second, and do not reach $P_G$. These
  demonstrations satisfy (A1)--(A3) of Theorem~\ref{thm:ideal}, so phase
  is needed even in the ideal case.
  \item[(b)] \textbf{Stall.} Let $P_S=\mathcal{U}[-\delta,\delta]$ with
  $0<\delta<\tfrac12$, and let the demonstrations go out and back,
  $\mathbf{x}_\rho=\mathbf{x}_0+\sin(\pi\rho)$. Then
  $\bar v_{\mathrm{free}}=0$ wherever the demonstrations go, so its
  rollouts never move and miss $p_\rho$ for every $\rho\in(0,1)$, even
  though they end with the right distribution $P_G=P_S$.
\end{itemize}
\end{proposition}

In (a), $\bar v_{\mathrm{free}}=8/3$ exactly on the interval
$(1+\delta,2-\delta)$ that both groups cross. As $\delta\to0$, the
rollouts from $0$ and $1$ end at $2.5$ and $4.5$ instead of $2$ and $5$,
and the smallest phase-free loss tends to $1/3$
(App.~\ref{app:proof-phase-necessary}). In one dimension
$\mu\,\bar v_{\mathrm{free}}=F_S-F_G$, where $F_S$ and $F_G$ are the
cumulative distribution functions of $P_S$ and $P_G$, so the phase-free
optimum depends on the demonstrations only through their endpoint
distributions and the time they spend at each state.

\paragraph{In our experiments.} In navigation scenario C, phase splits
rollouts left (45\%) or right (48\%) and cuts collisions from 29\% to 7\%
(Fig.~\ref{fig:qualitative_nav}). The aliasing result also covers
Push-T, although we have not measured how large $A$ is there. Push-T lies
outside Proposition~\ref{prop:marginals} because the pusher moves the
block the policy observes (Table~\ref{tab:scope}).

\subsection{Lever 2: Input Variation}
\label{app:input}

\paragraph{Smooth rollouts cannot separate supports exactly.} If $\pi$
is $L(\rho)$-Lipschitz, Gr\"onwall's inequality bounds how far apart two
of its rollouts can move (App.~\ref{app:proof-input}):
\begin{equation}\label{eq:gronwall}
  \big\|\Phi_{\rho_0\to\rho_1}(\mathbf{x})-\Phi_{\rho_0\to\rho_1}(\mathbf{y})\big\|
  \le K\,\|\mathbf{x}-\mathbf{y}\|,
  \qquad K=e^{\int_{\rho_0}^{\rho_1}L(\rho)\,d\rho}.
\end{equation}
When $K<\infty$ the rollout map is continuous, so it sends a connected
start support to a connected set and cannot produce exactly separated
supports. It can still produce a bimodal density whose modes are joined
by a thin bridge of intermediate rollouts. A finite $K$ does not by
itself make a policy average two modes; it limits how sharply the policy
can separate nearby inputs. The next two results make this precise,
Lemma~\ref{lem:split} for inputs that coincide and
Proposition~\ref{prop:bridge} for inputs that are close.

\begin{lemma}[A split after a shared input must come from the input]
\label{lem:split}
Suppose the demonstrations whose policy input at phase $\rho^*$ is
$(\mathbf{x}^*,o^*,\rho^*)$ leave $\mathbf{x}^*$ along two
constant-velocity branches $\mathbf{x}^*+(\rho-\rho^*)\mathbf{u}_k$,
$k=1,2$, with $\mathbf{u}_1\ne\mathbf{u}_2$ and weights $w_1,w_2>0$.
Then:
\begin{itemize}
  \item[(a)] the regression target $\bar v(\mathbf{x}^*,o^*,\rho^*)$ is the
  average $(w_1\mathbf{u}_1+w_2\mathbf{u}_2)/(w_1+w_2)$;
  \item[(b)] any policy whose rollouts follow both branches while seeing
  the same observations has $L(\rho)\ge1/(\rho-\rho^*)$ for
  $\rho>\rho^*$, which is not integrable at $\rho^*$;
  \item[(c)] with a deterministic policy in a deterministic environment,
  rollouts that are in the same state at $\rho^*$, robot and world,
  continue identically, so they follow at most one branch. Reaching both
  requires variation in the robot state or the world before $\rho^*$, and
  by (a) the MSE optimum steers different inputs to different branches
  only where the demonstrations at those inputs take different branches.
\end{itemize}
\end{lemma}

The $1/\rho$ bound of Theorem~\ref{thm:ideal}(iii) is the limiting case
$\rho^*=0$ of (b). The lemma also marks what a deterministic policy
cannot do. If the mode is set by something the policy never sees, such
as the demonstrator's intent given identical inputs, no deterministic
function of those inputs reproduces the split, and a stochastic policy
or a latent variable is the right tool. Phase does not help there, and
neither does the score penalty, which vanishes where demonstrations
coincide (Theorem~\ref{thm:score}(iii)). Sec.~\ref{sec:experiments}
constructs this case: the demonstrations coincide until
$\rho\approx0.15$, every MLP variant fails, and varying the demonstrated starts restores success.

\begin{proposition}[Bridge bound]\label{prop:bridge}
Let $\Phi$ be the rollout map from $\rho_0$ to $\rho_1$ of a policy with
$K=e^{\int_{\rho_0}^{\rho_1}L(\rho)\,d\rho}<\infty$. Let $A$ and $B$ be
closed sets of end states, such as two modes, at distance at least
$g>0$ from each other, and let $S_A$ and $S_B$ be the sets of starts
whose rollouts end in $A$ and in $B$. Call a start \emph{undecided} if
its rollout ends in neither.
\begin{itemize}
  \item[(a)] Every start whose distance to $S_A$ is positive but less
  than $g/K$ is undecided. For starts drawn from any distribution,
  therefore,
  \begin{equation}\label{eq:bridge}
    \Pr(\text{undecided})\ \ge\
    \Pr\big(0<\operatorname{dist}(\mathbf{x}_{\rho_0},S_A)<g/K\big).
  \end{equation}
  \item[(b)] Every segment from a point of $S_A$ to a point of $S_B$
  contains a stretch of undecided starts of length at least $\ell=g/K$.
  In particular, let $d=1$ and $\mathbf{x}_{\rho_0}\sim\mathcal{N}(m,\sigma^2)$.
  If $\ell>4\sigma$, the starts in $[m-2\sigma,m+2\sigma]$, 95\% of them,
  cannot reach both $A$ and $B$. If starts in that interval do reach
  both, then
  $\Pr(\text{undecided})\ge\varphi(2)\,\ell/\sigma\approx0.054\,\ell/\sigma$,
  where $\varphi$ is the standard normal density.
\end{itemize}
\end{proposition}

Proposition~\ref{prop:bridge} says what smoothness costs at a split:
around the boundary between the starts sent to each mode lies a shell of
undecided starts at least $g\,e^{-\int L}$ thick. A trained network has a
finite $L(\rho)$ on the states it visits, so it has such a shell. The
bound is a lower bound, so we read it as a qualitative prediction, not
a rate.
\begin{itemize}
  \item[--] \emph{Start variation.} For a shell of fixed width, the
  probability that a start lands in it falls roughly as $1/\sigma$ as the
  starts spread out. With a single shared start ($\sigma\to0$), every
  rollout follows one path, which is Lemma~\ref{lem:split}(c).
  \item[--] \emph{Score penalty.} By Theorem~\ref{thm:score} the penalty
  moves the target toward the locally heavier branch, which steepens the
  transition across the boundary. A steeper field has a larger $L$
  there, which is what a thinner shell requires. This is motivation, not
  a result about trained networks.
  \item[--] \emph{Metrics.} Apply the bound with $A$ and $B$ the two goal
  regions (scenario B), or the two corridors at the phase where the
  demonstrations pass the obstacle (scenario C). Rollouts in the shell
  reach neither, and appear among the undecided rollouts and collisions
  of Fig.~\ref{fig:qualitative_nav}. MMD and mode proportions measure the marginals
  of Proposition~\ref{prop:marginals} instead.
\end{itemize}
The proposition needs only a Lipschitz rollout map. For closed-loop
dynamics $\dot{\mathbf{x}}=f(\mathbf{x},\mathbf{u})$ with
$\mathbf{u}=\pi(\mathbf{x},\rho)$ and $f$
$L_x$-Lipschitz in the robot state and $L_u$-Lipschitz in the action, it
holds with
\begin{equation}\label{eq:closed-loop-K}
  K=e^{\int_{\rho_0}^{\rho_1}(L_x+L_uL(\rho))\,d\rho},
  \qquad\text{or}\qquad
  K=\prod_k\big(1+\Delta\rho\,(L_x+L_uL(\rho_k))\big)
\end{equation}
for Euler rollouts with step $\Delta\rho$. It therefore covers the
navigation unicycle of Eq.~\ref{eq:unicycle}, for which $L_u=1$ and
$L_x$ is the largest commanded forward speed (App.~\ref{app:proof-input}).
With a fixed context $c$, apply it for
each $c$; when the policy is also Lipschitz in $c$, the map from
$(\mathbf{x}_{\rho_0},c)$ to $\mathbf{x}_{\rho_1}$ is Lipschitz too, and
variation of $c$ counts as start variation. It does not cover Push-T. The
pusher moves the block the policy observes, so nearby rollouts see
different observations, and bounding their separation would need the
block's response to contact, which is not Lipschitz.
Lemma~\ref{lem:split}(a) and (c) do not need Lipschitz rollouts and
cover Push-T, where the randomized initial poses of the block and the
pusher supply the variation that (c) requires.

\subsection{Lever 3: Label Conflict}
\label{app:conflict}

OT-CFM removes label conflict by choosing the coupling: under
$\gamma^\star$ the straight paths do not cross, so $C_{\gamma^\star}=0$,
while the independent coupling of standard CFM gives conflicting labels
at every state (App.~\ref{app:proof-marginals}). BC cannot re-pair the
expert's demonstrations. Theorem~\ref{thm:ideal} identifies the
demonstrations whose own pairing is already the OT pairing, and
Theorem~\ref{thm:score} says what the score penalty does where conflict
remains.

\begin{theorem}[Ideal case: BC on minimum-effort demonstrations is
OT-CFM]\label{thm:ideal}
Assume:
\begin{itemize}
  \item[(A1)] the dynamics are single-integrator in $\mathbb{R}^d$,
  $\mathbf{u}=\dot{\mathbf{x}}$;
  \item[(A2)] $P_S$ and $P_G$ have finite second moments, and $P_S$ has a
  density;
  \item[(A3)] the demonstrations minimize the expected control effort
  $\mathcal{E}=\mathbb{E}\int_0^1\tfrac12\|\dot{\mathbf{x}}_\rho\|^2\,d\rho$
  among all random paths with these endpoint distributions.
\end{itemize}
Then:
\begin{itemize}
  \item[(i)] \textbf{Demonstrations are OT-paired straight lines.} Almost
  every demonstration is
  $\mathbf{x}_\rho=(1-\rho)\mathbf{x}_0+\rho\,\mathcal{T}(\mathbf{x}_0)$,
  where $\mathcal{T}=\nabla f$ ($f$ convex) is the Brenier map from $P_S$
  to $P_G$, so $(\mathbf{x}_0,\mathbf{x}_1)\sim\gamma^\star$ and a phase-labeled
  dataset $\mathcal{D}_\rho$ (\S\ref{sec:methods}) built from
  minimum-effort demonstrations is automatically OT-paired.
  \item[(ii)] \textbf{Same objective.}
  $\mathcal{L}_{\mathrm{BC}}(\phi)=\mathcal{L}^{\gamma^\star}_{\mathrm{CFM}}(\phi)$
  for every phase-conditioned policy $\pi_\phi$.
  \item[(iii)] \textbf{No label conflict.} Demonstrations never cross in
  state--phase space, so $C=0$ and $\bar v$ fits every demonstration
  exactly: $\bar v(\mathbf{x}_\rho,\rho)=\mathbf{x}_1-\mathbf{x}_0$. On
  $(0,1)$, $\bar v$ is $L(\rho)$-Lipschitz with
  $L(\rho)=\max\{1/\rho,1/(1-\rho)\}$, so each demonstration is the unique
  rollout of $\bar v$ on $[\rho_0,1)$ from its state at any
  $\rho_0\in(0,1)$.
\end{itemize}
\end{theorem}

(A3) is the zero-noise limit of planning as
inference~\cite{levine2018reinforcement} with $P_S$ and $P_G$ imposed
exactly, i.e., of the Schr\"odinger
bridge~\cite{mikami2004monge,leonard2012schrodinger}. Parts (i) and (ii)
are classical: (i) is the Lagrangian form of the Benamou--Brenier
formula, whose minimizers are McCann's displacement
interpolation~\cite{benamou2000computational,mccann1997convexity,villani2009optimal},
and (ii) follows by substitution. The content we use is (iii). With
minimum-effort demonstrations the expert's pairing is the OT pairing, so
label conflict vanishes and phase-conditioned BC has zero irreducible
loss. The cost is the singular Lipschitz bound at $\rho=0$: the ideal
policy decides the mode at the first instant, which is how it escapes
Proposition~\ref{prop:bridge} ($K=\infty$ from $\rho_0=0$).
Obstacle-avoiding and contact-rich demonstrations, including all of
ours, violate (A3). An obstacle-aware version would need a constrained
path cost and geodesic interpolation, and its no-crossing property would
need further assumptions. We therefore use Theorem~\ref{thm:ideal} as the
benchmark for zero conflict, not as a model of our tasks.

\paragraph{The score penalty.} Our regularizer adapts the divergence
matching of Huang et al.~\cite{huang_improving_2025}.
If a learned field $\mathbf{v}$ moves the same densities $p_\rho$ as a
target field $\mathbf{u}$, both satisfy the continuity equation, so
$\nabla\cdot\big(p_\rho(\mathbf{u}-\mathbf{v})\big)=0$, or equivalently
\begin{equation}\label{eq:residual}
  \nabla\cdot(\mathbf{u}-\mathbf{v})+(\mathbf{u}-\mathbf{v})\cdot\nabla\log p_\rho = 0 .
\end{equation}
Huang et al.\ show that the expected absolute value of the left side
bounds the total variation distance between the target and learned
probability paths, and they train flow matching models with a penalty
on it, using a conditional version (conditional divergence matching,
CDM) that is tractable for flow matching. We keep only the second term,
the velocity error along the score. Demonstrations give no closed form
for the divergence of the demonstrated flow, and divergence-based
regularizers built on our estimates of it were neutral or hurt
performance (App.~\ref{sec:div_ablation}), whereas the score of the demonstrated states can be
estimated directly. With $\mathbf{u}_\rho=\dot{\mathbf{x}}_\rho$ the
demonstrated velocity and $\mathbf{s}_\rho=\nabla_{\mathbf{x}}\log\hat p_\rho$
the score of a Gaussian kernel density estimate of the demonstrated
robot states at phase $\rho$ (App.~\ref{sec:score_kde}), the regularizer is
the $L_1$ penalty
\begin{equation}\label{eq:lreg}
  \mathcal{L}_{reg}(\phi) = \mathbb{E}_{\rho\sim\mathcal{U}[0,1]}\,
  \mathbb{E}\,\Big|\big(\mathbf{u}_\rho-\pi_\phi(\mathbf{x}_\rho,\rho)\big)\cdot\mathbf{s}_\rho(\mathbf{x}_\rho)\Big| .
\end{equation}
Huang et al.\ analyze the full residual of Eq.~\ref{eq:residual};
Theorem~\ref{thm:score} characterizes what this one term does to the MSE
optimum. At a state $\mathbf{x}$ and phase $\rho$ with
$\mathbf{s}=\mathbf{s}_\rho(\mathbf{x})\ne0$, let
$\hat{\mathbf{s}}=\mathbf{s}/\|\mathbf{s}\|$ and let
$b=\mathbf{u}_\rho\cdot\hat{\mathbf{s}}$ be the demonstrated velocity
along the score. Over the demonstrations at $(\mathbf{x},\rho)$, its mean
is $\bar b=\bar v(\mathbf{x},\rho)\cdot\hat{\mathbf{s}}$; let $m$ be its
median (the one closest to $\bar b$ if the median is not unique). With an
observation, read $(\mathbf{x},\rho)$ as the full policy input
$(\mathbf{x},\mathcal{O},\rho)$ in these averages and in
Theorem~\ref{thm:score}. The score itself depends only on the robot state
and phase, which are inputs of the policy, and that is all the proof
uses.

\begin{theorem}[Score regularization moves the policy toward the median
velocity along the score]\label{thm:score}
Let $\pi_\lambda$ minimize
$\mathcal{L}_{\mathrm{BC}}+\lambda\mathcal{L}_{reg}$ over all
phase-conditioned policies. Where $\mathbf{s}=0$, $\pi_\lambda=\bar v$.
Where $\mathbf{s}\ne0$:
\begin{itemize}
  \item[(i)] the component of $\pi_\lambda$ orthogonal to $\mathbf{s}$
  equals that of $\bar v$;
  \item[(ii)] $a_\lambda=\pi_\lambda\cdot\hat{\mathbf{s}}$ lies between
  $\bar b$ and $m$, satisfies $|a_\lambda-\bar b|\le\lambda\|\mathbf{s}\|/2$,
  and tends to $m$ as $\lambda\|\mathbf{s}\|\to\infty$;
  \item[(iii)] $\pi_\lambda=\bar v$ wherever the demonstrations at
  $(\mathbf{x},\rho)$ agree along $\mathbf{s}$, in particular wherever
  they do not cross (as in Theorem~\ref{thm:ideal}), and wherever $b$ is
  symmetric about $\bar b$.
\end{itemize}
\end{theorem}

\paragraph{What the regularizer does.} Across $\mathbf{s}$ the pointwise
objective is the squared loss alone. Along $\hat{\mathbf{s}}$ it is the
sum of $\mathbb{E}(a-b)^2$, minimized by the mean $\bar b$, and
$\lambda\|\mathbf{s}\|\,\mathbb{E}|a-b|$, minimized by the median $m$
(App.~\ref{app:proof-score}). The penalty therefore acts only where the
label conflict is positive along the score. It is not an OT surrogate:
it uses no endpoint information, is invariant to
$\mathbf{s}\to-\mathbf{s}$, is inactive where demonstrations do not
cross, and cannot break a symmetric tie. Where branches overlap, the
median lies in the heavier one, so the penalty is mode-seeking and
steepens transitions between branches. Its cost is bias: a large
$\lambda\|\mathbf{s}\|$ forfeits the marginal preservation of
Proposition~\ref{prop:marginals} and can suppress minority behavior
(App.~\ref{app:proof-score}). We apply it at splits because a smooth
network effectively averages nearby branches there, the overlapping
regime of Theorem~\ref{thm:score}; this too is motivation, not a result
about trained networks.

\subsection{Scope}
\label{app:scope}

\paragraph{Trained networks.} Every result concerns a population
optimum over all functions of the policy input, or the rollouts of a
given Lipschitz policy. We connect the theory to trained networks only
through their finite Lipschitz constants
(Proposition~\ref{prop:bridge}).

\paragraph{Nonholonomic dynamics.} Proposition~\ref{prop:marginals} needs
neither (A1) nor (A3). For $\dot{\mathbf{x}}=B(\mathbf{x})\mathbf{u}$, as
for the navigation unicycle of Eq.~\ref{eq:unicycle},
$B(\mathbf{x})\,\mathbb{E}[\mathbf{u}\mid\mathbf{x}_\rho=\mathbf{x},\rho]=\bar v(\mathbf{x},\rho)$,
so the optimum over actions rolls out along $\bar v$. Because the columns
of $B(\theta)$ are orthonormal, the squared loss on twists also equals
that on state velocities.

\paragraph{Push-T.} The policy observes the block, which the pusher moves
through contact. Each lever has a result that covers it: phase removes
temporal aliasing from the loss (\S\ref{app:phase}); at a shared input
the regression target is the branch average, and a deterministic closed
loop carries one input along one branch (Lemma~\ref{lem:split}(a),~(c));
and the score penalty acts as in Theorem~\ref{thm:score}. The results
that compare rollouts (Proposition~\ref{prop:marginals},
Eq.~\ref{eq:gronwall}, Lemma~\ref{lem:split}(b),
Proposition~\ref{prop:bridge}) do not cover it, because nearby rollouts
see different block poses.

\paragraph{Manifolds.} Parts (i)--(iii) of Theorem~\ref{thm:ideal}, apart
from the formula for $L(\rho)$, extend to Riemannian manifolds with
geodesics in place of straight lines~\cite{mccann2001polar,chen2024flow}.
On SE(2) and SE(3) these are geodesics of a Riemannian metric, which
generally differ from group-exponential curves because SE($n$) has no
bi-invariant metric.

\paragraph{Phase.} We treat $\rho$ as the integration variable. The
learned task-progress estimator of \S\ref{sec:methods} makes $\rho$ a
function of the observation, which the analysis does not model.

\paragraph{$L_1$.} Neither Theorem~\ref{thm:ideal} nor
Proposition~\ref{prop:marginals} extends to $L_1$. An $L_1$ control cost
does not determine the demonstrated velocity, being invariant to
reparametrization, and an $L_1$ loss learns the conditional median, which
need not transport the demonstrations.

\section{Proofs}
\label{app:proofs}

We used Lean 4.34.1 to verify all proofs.

\subsection{Proofs for the Setting and Lemma~\ref{lem:fm-is-bc}}
\label{app:proof-setting}

\paragraph{The phase-free optimum.} A phase-free policy sees the state
but not the phase, so its squared loss is minimized by
$\mathbb{E}[\dot{\mathbf{x}}_\rho\mid\mathbf{x}_\rho=\mathbf{x}]$ with
$\rho\sim\mathcal{U}[0,1]$ random. When the $p_\rho$ have densities,
Bayes' rule gives $\rho$ the conditional density
$p_\rho(\mathbf{x})/\int_0^1p_{\rho'}(\mathbf{x})\,d\rho'$ given
$\mathbf{x}_\rho=\mathbf{x}$, which gives Eq.~\ref{eq:vfree}.

\begin{proof}[Proof of Eq.~\ref{eq:general}]
Write $\dot{\mathbf{x}}=\dot{\mathbf{x}}_\rho$, $m=m(Z)$, $m'=m'(Z')$ and
$\pi'=\pi'(Z')$. All four have finite second moments: $\dot{\mathbf{x}}$
because $\mathbb{E}\int_0^1\|\dot{\mathbf{x}}_\rho\|^2\,d\rho<\infty$,
$\pi'$ by hypothesis, and $m$ and $m'$ because, by Jensen's inequality,
$\|\mathbb{E}[\dot{\mathbf{x}}\mid Z]\|^2\le\mathbb{E}[\|\dot{\mathbf{x}}\|^2\mid Z]$.
Split
\begin{equation*}
  \pi'-\dot{\mathbf{x}}=(\pi'-m')+(m'-m)+(m-\dot{\mathbf{x}}).
\end{equation*}
Expanding the squared norm gives the three terms of
Eq.~\ref{eq:general} plus three cross terms. Each cross term is zero
by the defining property of conditional expectation: for every
square-integrable $g$,
\begin{equation*}
  \mathbb{E}\big[(Y-\mathbb{E}[Y\mid W])\cdot g(W)\big]=0 .
\end{equation*}
\begin{itemize}
  \item[--] $\mathbb{E}[(m-\dot{\mathbf{x}})\cdot(\pi'-m')]=0$: take
  $Y=\dot{\mathbf{x}}$ and $W=Z$. Since $Z'=h(Z)$, $\pi'-m'$ is a function
  of $Z$.
  \item[--] $\mathbb{E}[(m-\dot{\mathbf{x}})\cdot(m'-m)]=0$: the same,
  since $m'-m$ is a function of $Z$.
  \item[--] $\mathbb{E}[(m'-m)\cdot(\pi'-m')]=0$: take $Y=m$ and $W=Z'$.
  Because $Z'$ is a function of $Z$, the tower property gives
  $\mathbb{E}[m\mid Z']=\mathbb{E}\big[\mathbb{E}[\dot{\mathbf{x}}\mid Z]\,\big|\,Z'\big]=\mathbb{E}[\dot{\mathbf{x}}\mid Z']=m'$,
  and $\pi'-m'$ is a function of $Z'$.
\end{itemize}
\end{proof}

\paragraph{The special cases.} Eq.~\ref{eq:decomp} is
Eq.~\ref{eq:general} with $Z'=Z=(\mathbf{x}_\rho,\rho)$, so $m'=m=\bar v$
and the last term vanishes. Eq.~\ref{eq:decomp-free} is
$Z=(\mathbf{x}_\rho,\rho)$ and $Z'=\mathbf{x}_\rho$, with
$h(\mathbf{x},\rho)=\mathbf{x}$, $m=\bar v$ and $m'=\bar v_{\mathrm{free}}$.
With an observation, $Z=(\mathbf{x}_\rho,\mathcal{O}_\rho,\rho)$ and
$Z'=(\mathbf{x}_\rho,\mathcal{O}_\rho)$, with $h$ dropping the phase.
In each case the minimizer over all policies of $Z'$ is $m'$, which sets
the fit error to zero.

\begin{proof}[Proof of Lemma~\ref{lem:fm-is-bc}]
(a) Substituting $\mathbf{x}_\rho=(1-\rho)\mathbf{x}_0+\rho\mathbf{x}_1$ and
$\dot{\mathbf{x}}_\rho=\mathbf{x}_1-\mathbf{x}_0$ into Eq.~\ref{eq:lbc}
gives Eq.~\ref{eq:cfm} term by term; the rest is
Eq.~\ref{eq:decomp}. When $P_S$ has a density,
Theorem~\ref{thm:ideal}(iii) gives $C_{\gamma^\star}=0$.
(b) Both procedures solve the same initial-value problem.
(c) For straight demonstrations the velocity $\mathbf{x}_1-\mathbf{x}_0$
does not depend on $\rho$, so its distribution is the same at every
phase. For $\mathbf{x}_\rho=\sin(\pi\rho)$ the velocity at phase $\rho$
is $\pi\cos(\pi\rho)$, which changes with $\rho$.
\end{proof}

\subsection{Proof of Proposition~\ref{prop:marginals}, and a Closed-Form
Example}
\label{app:proof-marginals}

\begin{proof}
For a smooth, compactly supported $h$,
$\frac{d}{d\rho}\mathbb{E}\,h(\mathbf{x}_\rho)=\mathbb{E}[\nabla h(\mathbf{x}_\rho)\cdot\dot{\mathbf{x}}_\rho]=\mathbb{E}[\nabla h(\mathbf{x}_\rho)\cdot\bar v(\mathbf{x}_\rho,\rho)]$.
The second step averages the velocity first, which is allowed because
$\nabla h(\mathbf{x}_\rho)$ is fixed once $\mathbf{x}_\rho$ is; this is
the weak form of the continuity equation. Rollouts of $\bar v$ satisfy
the same equation from the same initial distribution, and for such a
Lipschitz field its solution is unique~\cite[Sec.~8.1]{ambrosio2008gradient};
the regularity this needs is checked below. Integrating over
$\rho\in[0,1]$ and using
$\int_0^1p_\rho\,\bar v\,d\rho=\mu\,\bar v_{\mathrm{free}}$
(Eq.~\ref{eq:vfree}) gives the phase-free identity.
\end{proof}

\paragraph{The phase-free identity in one dimension.} For $d=1$,
integrating $\frac{d}{dx}(\mu\,\bar v_{\mathrm{free}})=p_0-p_1$ gives
$\mu\,\bar v_{\mathrm{free}}=F_S-F_G$, where $F_S$ and $F_G$ are the
cumulative distribution functions of $P_S$ and $P_G$. The constant of
integration is zero because
$\int|\mu\,\bar v_{\mathrm{free}}|\,dx\le\mathbb{E}\int_0^1|\dot{\mathbf{x}}_\rho|\,d\rho<\infty$.

\paragraph{Regularity.} The uniqueness step uses the theory of Ambrosio et
al.~\cite[Sec.~8.1]{ambrosio2008gradient} for the Lipschitz extension of
$\bar v$. A sufficient condition is
$\int_{\rho_0}^{\rho_1}\big(L(\rho)+\|\bar v(0,\rho)\|\big)\,d\rho<\infty$,
which bounds $\bar v$ and its Lipschitz constant on every ball by
integrable functions of $\rho$. The second term is finite whenever
$\mathbb{E}\|\mathbf{x}_{\rho_0}\|<\infty$: for every $\mathbf{x}$,
$\|\bar v(0,\rho)\|\le\|\bar v(\mathbf{x},\rho)\|+L(\rho)\|\mathbf{x}\|$,
and averaging over $\mathbf{x}\sim p_\rho$ bounds it by
$\mathbb{E}\|\bar v(\mathbf{x}_\rho,\rho)\|+L(\rho)\,\mathbb{E}\|\mathbf{x}_\rho\|$,
where
$\mathbb{E}\|\mathbf{x}_\rho\|\le\mathbb{E}\|\mathbf{x}_{\rho_0}\|+\mathbb{E}\int_0^1\|\dot{\mathbf{x}}_\rho\|\,d\rho$.

\begin{figure}[t]
\centering
\includegraphics[width=\linewidth]{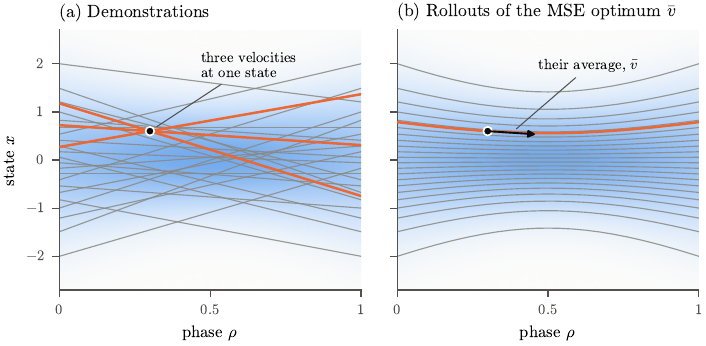}
\caption{Averaging velocities does not average the distribution: the
closed-form example of App.~\ref{app:proof-marginals} in one dimension.
Shading is the marginal density $p_\rho$, the same in both panels.
(a)~Straight demonstrations between independently drawn standard
Gaussian endpoints. They cross everywhere, so demonstrations through the
same state and phase carry different velocities (orange: three through
the marked point) and the label conflict is positive. (b)~Rollouts of
the MSE optimum $\bar v$ from the same starts. At each state $\bar v$ is
the average of the demonstrated velocities there (arrow; the middle
orange line in (a) has the same slope). The rollouts do not cross, yet
they reproduce $p_\rho$ at every phase (Proposition~\ref{prop:marginals}),
and each ends where it started.}
\label{fig:rerouting}
\end{figure}

\paragraph{A closed-form example.} Take straight paths between
independent endpoints $\mathbf{x}_0,\mathbf{x}_1\sim\mathcal{N}(0,I)$,
i.e., standard CFM (Fig.~\ref{fig:rerouting}a). Then
$\mathbf{x}_\rho\sim\mathcal{N}(0,\sigma_\rho^2I)$ with
$\sigma_\rho^2=(1-\rho)^2+\rho^2$. The velocity
$\mathbf{x}_1-\mathbf{x}_0$ and the state $\mathbf{x}_\rho$ are jointly
Gaussian with covariance $\big(\rho-(1-\rho)\big)I=(2\rho-1)I$, so the
average velocity at a state is
\begin{equation*}
  \bar v(\mathbf{x},\rho)
  =\mathbb{E}[\mathbf{x}_1-\mathbf{x}_0\mid\mathbf{x}_\rho=\mathbf{x}]
  =\frac{2\rho-1}{\sigma_\rho^2}\,\mathbf{x},
\end{equation*}
which is $L(\rho)$-Lipschitz with $L(\rho)=|2\rho-1|/\sigma_\rho^2\le1$.
Every state receives conflicting labels ($C_\gamma>0$): many
demonstrations with different velocities pass through it. Yet since
$\frac{d}{d\rho}\sigma_\rho=(2\rho-1)/\sigma_\rho$, the rollout of
$\bar v$ from $\mathbf{x}(0)$ is $\mathbf{x}(\rho)=\sigma_\rho\,\mathbf{x}(0)$
(Fig.~\ref{fig:rerouting}b). It matches $p_\rho$ at every phase, because
$\sigma_\rho\,\mathbf{x}(0)\sim\mathcal{N}(0,\sigma_\rho^2I)$, and it ends
at $\mathbf{x}(1)=\mathbf{x}(0)$. The rollouts never cross: they contract
toward the center until $\rho=\tfrac12$, where $\bar v=0$ everywhere and
every rollout momentarily stops, and then expand again. Averaging the
velocities preserved every marginal and replaced the random pairing by
the identity, which is the OT pairing of $\mathcal{N}(0,I)$ with itself.

\subsection{Proof of Proposition~\ref{prop:phase-necessary}}
\label{app:proof-phase-necessary}

\begin{proof}
(a) The map $\mathcal{T}$ sends the first block to $[2-\delta,2+\delta]$
and the second to $[5-\delta,5+\delta]$, and $2+\delta<5-\delta$, so it
is increasing and hence the Brenier map onto $P_G=\mathcal{T}_\#P_S$. The
straight demonstrations are therefore minimum-effort
(Theorem~\ref{thm:ideal}(i)), so $C=0$ and $\bar v$ fits every
demonstration (Theorem~\ref{thm:ideal}(iii)). Here $\bar v=2$ on the
region of state--phase space swept by the first group and $\bar v=4$ on
the region swept by the second, so the rollouts of $\bar v$ are the
demonstrations themselves and reproduce every $p_\rho$.

The first group moves at speed 2 and occupies $[-\delta,2+\delta]$; the
second moves at speed 4 and occupies $[1-\delta,5+\delta]$. At phase
$\rho$ they lie in $[2\rho-\delta,2\rho+\delta]$ and
$[1+4\rho-\delta,1+4\rho+\delta]$, which are disjoint, so at each state
and phase only one group is present. Let $\mu_k$ be the occupation
density of group $k$, the time its demonstrations spend near each state
per unit length. By Eq.~\ref{eq:vfree},
$\bar v_{\mathrm{free}}=(2\mu_1+4\mu_2)/(\mu_1+\mu_2)$. Each $\mu_k$ is
continuous and positive on the interior of its occupied interval, so
$\bar v_{\mathrm{free}}=2$ on $(-\delta,1-\delta]$,
$\bar v_{\mathrm{free}}=4$ on $[2+\delta,5+\delta)$, and
$2<\bar v_{\mathrm{free}}<4$ on $(1-\delta,2+\delta)$, where both groups
pass. On $(1+\delta,2-\delta)$ every demonstration of either group is
present, $\mu_1=\tfrac12\cdot\tfrac12=\tfrac14$ and
$\mu_2=\tfrac12\cdot\tfrac14=\tfrac18$, so
$\bar v_{\mathrm{free}}=8/3$. There $\bar v\ne\bar v_{\mathrm{free}}$, so
$A>0$, and by Eq.~\ref{eq:decomp-free} every phase-free policy has
$\mathcal{L}_{\mathrm{BC}}\ge A>0$. As $\delta\to0$,
$A\to\tfrac14(2-\tfrac83)^2+\tfrac18(4-\tfrac83)^2=\tfrac13$.

Because $\bar v_{\mathrm{free}}$ is continuous and positive on
$I=(-\delta,5+\delta)$, its rollouts in $I$ are unique and increasing,
and the time to travel from $x$ to $y>x$ is
$\tau(x,y)=\int_x^y dz/\bar v_{\mathrm{free}}(z)$. With
$G(y)=\int_0^y dz/\bar v_{\mathrm{free}}(z)$, the rollout map is
$\Phi(x)=G^{-1}(G(x)+1)$, which is continuous and strictly increasing.
For a start $a\in(-\delta,\delta]$ of the first group, $(a,a+2)$
contains $(1-\delta,a+2)$, where $\bar v_{\mathrm{free}}>2$, and
$\bar v_{\mathrm{free}}\ge2$ on the rest, so $\tau(a,a+2)<1$. The rollout
reaches $\mathcal{T}(a)=a+2$ before $\rho=1$ and moves on, so
$\Phi(a)>\mathcal{T}(a)$; it stays in $I$ because its speed is at most
4. For a start $b\in[1-\delta,1+\delta)$ of the second group,
$(b,b+4)$ contains $(b,2+\delta)$, where $\bar v_{\mathrm{free}}<4$, so
$\tau(b,b+4)>1$ and $\Phi(b)<\mathcal{T}(b)$.

Finally, $\Phi_\#P_S\ne P_G$. Since $\Phi$ is strictly increasing,
$\Pr(\Phi(\mathbf{x}_0)\le\Phi(b))=F_S(b)$. Since $\mathcal{T}$ is strictly
increasing and pushes $P_S$ to $P_G$, $F_G(\mathcal{T}(b))=F_S(b)$. For
$b\in(1-\delta,1+\delta)$, $\mathcal{T}(b)\in(5-\delta,5+\delta)$, where
$P_G$ has positive density, and $\Phi(b)<\mathcal{T}(b)$, so
$F_G(\Phi(b))<F_G(\mathcal{T}(b))=F_S(b)$. The two distribution functions
differ at $\Phi(b)$.

In the limit $\delta\to0$, $\bar v_{\mathrm{free}}$ is 2 on $[0,1)$, $8/3$
on $(1,2)$ and 4 on $(2,5]$. The rollout from 0 spends $1/2$ on $[0,1]$
and $3/8$ on $[1,2]$, and ends at $2+4\cdot\tfrac18=2.5$; the rollout
from 1 spends $3/8$ on $[1,2]$ and ends at $2+4\cdot\tfrac58=4.5$.

(b) At phase $\rho$ every demonstration has velocity $\pi\cos(\pi\rho)$
and is shifted by the same $\sin(\pi\rho)$, so distinct starts never meet
at the same phase. Thus $C=0$, $\bar v(\mathbf{x},\rho)=\pi\cos(\pi\rho)$,
which is $0$-Lipschitz, and its rollouts reproduce every demonstration.
Since $P_G=P_S$, the one-dimensional identity of
App.~\ref{app:proof-marginals} gives $\mu\,\bar v_{\mathrm{free}}=F_S-F_G=0$,
so $\bar v_{\mathrm{free}}=0$ on $(-\delta,1+\delta)$, where $\mu>0$. The
same follows directly from Eq.~\ref{eq:vfree}: a pass at speed $c$
spends time proportional to $1/c$ near each state, so it contributes
$\pm c\cdot\frac1c=\pm1$ to the numerator, and the outward and return
passes cancel. The rollouts from $\mathbf{x}_0\in(-\delta,\delta)$
therefore stay at $\mathbf{x}_0$, while for $\rho\in(0,1)$ the
demonstrations are shifted by $\sin(\pi\rho)>0$, so $p_\rho\ne P_S$; at
$\rho=\tfrac12$ the two supports are disjoint. Every occupied state is
visited at phases $\rho$ and $1-\rho$ with opposite velocities, so
$A>0$ and every phase-free policy has $\mathcal{L}_{\mathrm{BC}}>0$.
\end{proof}

\subsection{Proofs for Input Variation}
\label{app:proof-input}

\paragraph{Gr\"onwall.} If $\pi$ is $L(\rho)$-Lipschitz, two rollouts
$\mathbf{z}_\rho,\mathbf{z}'_\rho$ satisfy
$\frac{d}{d\rho}\|\mathbf{z}_\rho-\mathbf{z}'_\rho\|\le\|\pi(\mathbf{z}_\rho,\rho)-\pi(\mathbf{z}'_\rho,\rho)\|\le L(\rho)\,\|\mathbf{z}_\rho-\mathbf{z}'_\rho\|$
wherever they differ, and Gr\"onwall's inequality gives
Eq.~\ref{eq:gronwall}. For closed-loop dynamics
$\dot{\mathbf{x}}=f(\mathbf{x},\pi(\mathbf{x},\rho))$,
$\|f(\mathbf{x},\pi(\mathbf{x},\rho))-f(\mathbf{y},\pi(\mathbf{y},\rho))\|\le(L_x+L_uL(\rho))\|\mathbf{x}-\mathbf{y}\|$,
and the same argument applies. An Euler step
$\mathbf{x}\mapsto\mathbf{x}+\Delta\rho\,f(\mathbf{x},\pi(\mathbf{x},\rho_k))$
is $\big(1+\Delta\rho\,(L_x+L_uL(\rho_k))\big)$-Lipschitz, and the rollout
map is their composition. For the unicycle of Eq.~\ref{eq:unicycle},
$f(\mathbf{x},\mathbf{u})=B(\theta)\mathbf{u}$. The columns of $B(\theta)$
are orthonormal, so $\|B(\theta)(\mathbf{u}-\mathbf{u}')\|=\|\mathbf{u}-\mathbf{u}'\|$
and $L_u=1$. Only the first column depends on the state, and
$\|B(\theta)\mathbf{u}-B(\theta')\mathbf{u}\|=|v|\,\|(\cos\theta-\cos\theta',\sin\theta-\sin\theta')\|\le|v|\,|\theta-\theta'|$,
so $L_x$ is the largest commanded forward speed $|v|$.

\begin{proof}[Proof of Lemma~\ref{lem:split}]
(a) is the conditional mean over the demonstrations at
$(\mathbf{x}^*,o^*,\rho^*)$. (b) At phase $\rho$ the two branches are
$(\rho-\rho^*)\|\mathbf{u}_1-\mathbf{u}_2\|$ apart and their velocities
differ by $\|\mathbf{u}_1-\mathbf{u}_2\|$. Both rollouts see the same
observation, so the ratio bounds the Lipschitz constant in the robot
state; it is exactly $1/(\rho-\rho^*)$, and
$\int_{\rho^*}^{1}d\rho/(\rho-\rho^*)=\infty$. (c) A deterministic policy
in a deterministic environment makes the closed loop a deterministic
system, so with unique solutions its future is a function of its state
at $\rho^*$; the last sentence is (a) applied at each input.
\end{proof}

\begin{proof}[Proof of Proposition~\ref{prop:bridge}]
(a) $\Phi$ is continuous, so $S_A$ and $S_B$ are closed. For
$\mathbf{x}\in S_A$ and $\mathbf{y}\in S_B$,
$g\le\|\Phi(\mathbf{x})-\Phi(\mathbf{y})\|\le K\|\mathbf{x}-\mathbf{y}\|$
by Eq.~\ref{eq:gronwall}, so every point of $S_B$ is at least $g/K$
from $S_A$. A start with $0<\operatorname{dist}(\mathbf{x}_{\rho_0},S_A)<g/K$
is therefore in neither $S_A$ nor $S_B$.

(b) Parametrize the segment from $\mathbf{a}\in S_A$ to $\mathbf{b}\in S_B$
by arc length $t\in[0,\|\mathbf{b}-\mathbf{a}\|]$. Let $t_1$ be the
largest $t$ whose point is in $S_A$, and $t_2$ the smallest $t\ge t_1$
whose point is in $S_B$; both exist because the sets are closed. The
open sub-segment between them meets neither set, and its length is at
least the distance between its endpoints, which is at least $g/K$ by
(a). For $d=1$, let $W=[m-2\sigma,m+2\sigma]$. If starts in $W$ reach
both $A$ and $B$, the undecided sub-interval between two of them lies in
$W$ and has length at least $\ell$. This is impossible when
$\ell>4\sigma$. When $\ell\le4\sigma$, the density of
$\mathcal{N}(m,\sigma^2)$ is at least $\varphi(2)/\sigma$ on $W$, so the
sub-interval has probability at least $\varphi(2)\,\ell/\sigma$, with
$\varphi(2)=e^{-2}/\sqrt{2\pi}\approx0.054$.
\end{proof}

For $\mathbf{x}_{\rho_0}\sim\mathcal{N}(\mathbf{m},\sigma^2I)$ in
$\mathbb{R}^d$, apply (b) on each line parallel to a fixed unit vector
$\mathbf{e}$: given the other coordinates, the coordinate along
$\mathbf{e}$ is $\mathcal{N}(\mathbf{m}\cdot\mathbf{e},\sigma^2)$. The
probability of an undecided start is then at least
$0.054\,\ell/\sigma$ times the probability of drawing a line whose
starts within $2\sigma$ of its center reach both $A$ and $B$.

\subsection{Proof of Theorem~\ref{thm:ideal}}
\label{app:proof-ideal}

\begin{proof}
(i) For each path, Jensen's inequality gives
\begin{equation}\label{eq:jensen}
  \tfrac12\|\mathbf{x}_1-\mathbf{x}_0\|^2
  =\tfrac12\Big\|\int_0^1\dot{\mathbf{x}}_\rho\,d\rho\Big\|^2
  \le\int_0^1\tfrac12\|\dot{\mathbf{x}}_\rho\|^2\,d\rho ,
\end{equation}
with equality if and only if the velocity is constant. Since
$(\mathbf{x}_0,\mathbf{x}_1)$ is a coupling of $P_S$ and $P_G$, averaging
gives
$\mathcal{E}\ge\tfrac12\mathbb{E}\|\mathbf{x}_1-\mathbf{x}_0\|^2\ge\tfrac12W_2^2(P_S,P_G)$.
Straight lines between $\gamma^\star$-paired endpoints attain both
bounds, so every minimizer does: its paths are straight and its
endpoints are $W_2$-optimally paired. By (A2) and Brenier's theorem,
$\gamma^\star$ is unique and supported on the graph of
$\mathcal{T}=\nabla f$~\cite{brenier1991polar,villani2009optimal}.

(ii) Substitute $\mathbf{x}_\rho=(1-\rho)\mathbf{x}_0+\rho\mathbf{x}_1$ and
$\dot{\mathbf{x}}_\rho=\mathbf{x}_1-\mathbf{x}_0$ from (i) into
Eq.~\ref{eq:lbc}. Lemma~\ref{lem:fm-is-bc} extends this identity to
every coupling.

(iii) Take two starts $\mathbf{a},\mathbf{b}$ and let
$\Delta_0=\mathbf{a}-\mathbf{b}$ and
$\Delta_1=\mathcal{T}(\mathbf{a})-\mathcal{T}(\mathbf{b})$. Because $f$
is convex, $\mathcal{T}$ is monotone,
$\langle\Delta_0,\Delta_1\rangle\ge0$, so the two demonstrations' states
at phase $\rho$ satisfy
\begin{equation}\label{eq:monotone}
  \|\mathbf{x}_\rho-\mathbf{x}'_\rho\|^2
  = \|(1-\rho)\Delta_0+\rho\Delta_1\|^2
  \ \ge\ (1-\rho)^2\|\Delta_0\|^2+\rho^2\|\Delta_1\|^2 .
\end{equation}
For $\rho<1$, equal states force $\mathbf{a}=\mathbf{b}$: demonstrations
never cross, so the phase-$\rho$ state determines the start and hence
the velocity, and $C=\mathcal{L}_{\mathrm{BC}}(\bar v)=0$. The velocities
differ by $\Delta_1-\Delta_0$, and by Eq.~\ref{eq:monotone},
$\|\Delta_1-\Delta_0\|^2\le\|\Delta_0\|^2+\|\Delta_1\|^2\le\|\mathbf{x}_\rho-\mathbf{x}'_\rho\|^2/\min(\rho,1-\rho)^2$,
which is the bound on $L(\rho)$. Every $\mathbf{x}\in\mathbb{R}^d$ can be
written in exactly one way as $(1-\rho)\mathbf{a}+\rho\mathbf{t}$ with
$\mathbf{t}\in\partial f(\mathbf{a})$, because
$\tfrac{1-\rho}{2}\|\cdot\|^2+\rho f$ is strongly
convex~\cite[Prop.~12.60]{rockafellar1998variational}; setting
$\bar v(\mathbf{x},\rho)=\mathbf{t}-\mathbf{a}$ extends the bound to all
of $\mathbb{R}^d$, since $\partial f$ is monotone too. Each demonstration
is a rollout of $\bar v$, and it is the only one from its phase-$\rho_0$
state: two rollouts $\mathbf{z}_\rho,\mathbf{z}'_\rho$ satisfy
$\frac{d}{d\rho}\|\mathbf{z}_\rho-\mathbf{z}'_\rho\|\le L(\rho)\,\|\mathbf{z}_\rho-\mathbf{z}'_\rho\|$,
and $L(\rho)$ is bounded on every $[\rho_0,\rho_1]\subset(0,1)$, so by
Gr\"onwall's inequality rollouts that agree at $\rho_0$ agree on
$[\rho_0,\rho_1]$.
\end{proof}

\subsection{Proof of Theorem~\ref{thm:score}, and Properties of the Score
Penalty}
\label{app:proof-score}

\begin{proof}
Both losses average over the demonstrations at each policy input
$(\mathbf{x},\rho)$, or $(\mathbf{x},\mathcal{O},\rho)$ with an
observation, and $\mathbf{s}$ is a function of that input, so
$\pi_\lambda(\mathbf{x},\rho)$ minimizes
$J(\mathbf{v})=\mathbb{E}\|\mathbf{v}-\mathbf{u}_\rho\|^2+\lambda\,\mathbb{E}|(\mathbf{u}_\rho-\mathbf{v})\cdot\mathbf{s}|$
over those demonstrations. Where $\mathbf{s}=0$, $J$ is the squared loss
alone. Otherwise, writing $\mathbf{v}=a\hat{\mathbf{s}}+\mathbf{v}_\perp$
and $\mathbf{u}_\rho=b\hat{\mathbf{s}}+\mathbf{u}_\perp$ splits $J$ into
$\mathbb{E}\|\mathbf{v}_\perp-\mathbf{u}_\perp\|^2$, which is minimized by
$\mathbb{E}\,\mathbf{u}_\perp$ and gives (i), and
$g(a)=\mathbb{E}(a-b)^2+\lambda\|\mathbf{s}\|\,\mathbb{E}|a-b|$. The
function $g$ is strictly convex, with subgradient
$2(a-\bar b)+\lambda\|\mathbf{s}\|\,h(a)$, where $h(a)$ is the
subgradient of $\mathbb{E}|a-b|$. Where $b$ has no atom at $a$,
$h(a)=\Pr(b<a)-\Pr(b>a)$, which gives the stationarity condition
$\mathbf{v}=\bar v+\tfrac{\lambda}{2}\,\mathbb{E}\big[\operatorname{sgn}\big((\mathbf{u}_\rho-\mathbf{v})\cdot\mathbf{s}\big)\big]\,\mathbf{s}$.
In general, $h(a)\subseteq[0,1]$ above the smallest median of $b$,
$h(a)\subseteq[-1,0]$ below the largest, and $0\in h(a)$ exactly at the
medians. At $a_\lambda$ the subgradient contains 0, so
$|a_\lambda-\bar b|\le\lambda\|\mathbf{s}\|/2$. Because $2(a-\bar b)$ has
the sign of $a-\bar b$, the subgradient is negative when $a$ is below
both $\bar b$ and the largest median, and positive when $a$ is above both
$\bar b$ and the smallest median, so $a_\lambda$ lies between $\bar b$
and $m$. As $\lambda\|\mathbf{s}\|\to\infty$, the minimizers of
$g/(\lambda\|\mathbf{s}\|)$ approach the medians of $b$, and the
quadratic term selects the one closest to $\bar b$; this proves (ii).
Finally, 0 is a subgradient at $a=\bar b$, i.e., $a_\lambda=\bar b$,
exactly when $\bar b$ is a median of $b$, which holds if $b$ is constant
or symmetric about $\bar b$; with (i) this gives (iii).
\end{proof}

\paragraph{Size and direction of the shift.} Where $b$ has no atom at
$a_\lambda$, the stationarity condition reads
$a_\lambda=\bar b+\tfrac{\lambda\|\mathbf{s}\|}{2}\big(\Pr(b>a_\lambda)-\Pr(b<a_\lambda)\big)$:
the prediction moves in proportion to how unevenly the demonstrations
split around it, toward the side with more of them. The penalty depends
on $\mathbf{s}$ only through its axis, since replacing $\mathbf{s}$ by
$-\mathbf{s}$ leaves $\mathcal{L}_{reg}$ unchanged, so it cannot prefer
moving up the density over moving down it; the direction of the shift is
set by where the median lies relative to the mean. With velocities
$\pm1$ along the score, equally likely, $a_\lambda=0$ for every
$\lambda$, so an exact symmetric tie is not broken. With velocity 0 with
probability $\tfrac34$ and 4 with probability $\tfrac14$, and
$\lambda\|\mathbf{s}\|=2$, the mean is 1, the median is 0 and
$a_\lambda=\tfrac12$, a shift against $\mathbf{s}$; reflecting the law
gives a shift along $\mathbf{s}$.

\paragraph{Bias.} If a third of the demonstrations at a state move along
$\hat{\mathbf{s}}$ at speed 3 and the rest do not, then $\bar b=1$,
$m=0$ and $a_\lambda=\max\{1-\lambda\|\mathbf{s}\|/6,0\}$, so for
$\lambda\|\mathbf{s}\|\ge6$ the regularized policy ignores the moving
third. More generally, $\pi_\lambda\ne\bar v$ wherever $\mathbf{s}\ne0$
and $\bar b$ is not a median of $b$, so the rollouts of $\pi_\lambda$
need not reproduce $p_\rho$ (Proposition~\ref{prop:marginals}), and
minority behavior can be suppressed.

\paragraph{Realizability.} These pointwise laws arise from genuine
demonstration distributions. At an interior phase $\rho^*$, draw
$\mathbf{x}_{\rho^*}=Z\sim\mathcal{N}(1,1)$ independently of the velocity
$u$ and set $\mathbf{x}_\rho=Z+(\rho-\rho^*)u$. The demonstrations at
$x=0$ then have the distribution of $u$, and the score of $p_{\rho^*}$ at
$x=0$ is 1, or $1/(1+h^2)$ for a Gaussian kernel estimate with bandwidth
$h$.

\section{KDE Score Calculation}
\label{sec:score_kde}

The kernel score $\nabla\log \hat{p}_\rho$ is the gradient of a Gaussian kernel density estimate, built at each phase from the demonstrations at that phase and expressed in each pose's body tangent space through the log map, 
\begin{equation}
\hat p_\rho(\mathbf{x}) = \frac{1}{M}\sum_{j=1}^{M}\mathcal{N}\big(\mathbf{x};\mathbf{x}^{(j)}_\rho,h^2 I\big),
\qquad
\nabla_{\mathbf{x}}\log\hat p_\rho(\mathbf{x}) = \frac{1}{h^2}\sum_{j=1}^{M} w_j(\mathbf{x})\big(\mathbf{x}^{(j)}_\rho-\mathbf{x}\big),
\end{equation}
with $w_j(\mathbf{x}) \propto \exp\!\big(-\|\mathbf{x}^{(j)}_\rho-\mathbf{x}\|^2/2h^2\big)$ normalized to sum to one.

\textbf{Push-T.} For Push-T the kernel score is computed over the pusher position only, in pixel coordinates ($\mathbb{R}^2$, bandwidth $h=32$\,px), from the training episodes' pusher positions at each point of a 128-point phase grid. It is a direction in the same space as the pusher phase velocity that the policy predicts, and it depends only on inputs of the policy, as Theorem~\ref{thm:score} requires.

\textbf{Bandwidth.} A fixed bandwidth attenuates the score where the demonstrations are narrow: for a Gaussian marginal of spread $\sigma$, the kernel score is $\sigma^2/(\sigma^2+h^2)$ times the true score (Realizability, in the proof of Theorem~\ref{thm:score}). The score enters $\mathcal{L}_{reg}$ only through its axis and the weight $\lambda\|\mathbf{s}\|$ (Theorem~\ref{thm:score}), so for a locally Gaussian marginal this attenuation lowers the effective weight in narrow regions without changing the axis of the correction. This is why we accept a fixed-bandwidth KDE for the score but not for the divergence targets of App.~\ref{sec:div_ablation}, which enter the loss as regression targets.

\begin{figure}[htbp]
    \centering
    \includegraphics[width=0.75\linewidth]{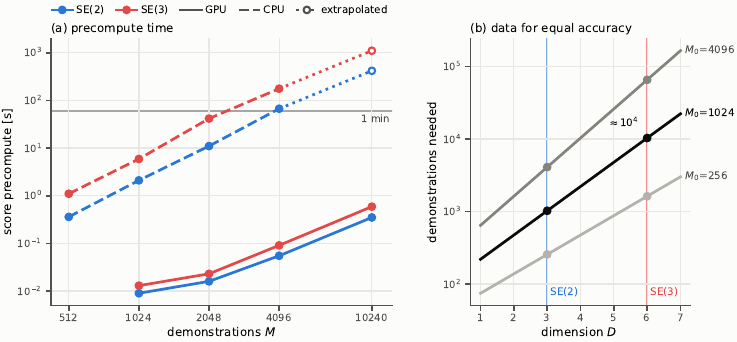}
    \caption{Cost of the kernel score on $\mathrm{SE}(2)$ and $\mathrm{SE}(3)$. (a) Time to precompute it over 51 phase steps against the number of demonstrations $M$ (GPU: RTX 4090, float32, fused kernels; CPU: 16 threads, float64). Extrapolated points use the per-pair cost at $M=4096$ and are lower bounds. (b) Demonstrations needed in $D$ dimensions to match the accuracy of $M_0$ demonstrations on $\mathrm{SE}(2)$, $M_0^{(D+6)/9}$, from the $M^{-4/(D+6)}$ rate of kernel density gradient estimates \cite{chacon2011asymptotics}; an order of magnitude, not a prediction.}
    \label{fig:score_comp_cost}
\end{figure}

\textbf{Extending the Score to $\mathrm{SE}(3)$.} For $M$ demonstrations and $N$ phase steps it costs $\mathcal{O}(NM^2)$ pairwise log-map evaluations. It is computed once before training, and no policy needs it at inference. The estimator carries over to $\mathrm{SE}(3)$ unchanged, with six-dimensional twists in place of three-dimensional ones. A direct implementation costs a small constant factor more per pair: $1.4$--$1.7\times$ on a GPU and $2.6$--$3.8\times$ on a CPU (Figure~\ref{fig:score_comp_cost}). The larger cost is statistical. Even with the best bandwidth, the mean squared error of a kernel estimate of a density gradient decays as $M^{-4/(D+6)}$ in $D$ dimensions \cite{chacon2011asymptotics}. Matching the accuracy that $10^3$ demonstrations give on $\mathrm{SE}(2)$ ($D=3$) therefore takes on the order of $10^4$ on $\mathrm{SE}(3)$ ($D=6$), and the number of pairs grows about a hundredfold. Even so, the precompute stays under a second on a single GPU (Figure~\ref{fig:score_comp_cost}). How much of this statistical cost applies depends on how many of the added degrees of freedom the demonstrations actually vary in. It can be reduced by summing only over the $k$ nearest neighbors, which brings the kernel evaluations down to $\mathcal{O}(NMk)$, or by replacing the kernel estimate with a learned score model.

\section{Planner Details}
\label{sec:planner_details}
The planner solves for the optimal trajectory using Levenberg–Marquardt optimization with the following objective:

\begin{multline}
\min_{\{T_i\}_{0}^{N},\{u_i\}_{0}^{N-1}} \tfrac12\Big[
 w_{d}\sum_{i=0}^{N-1}\big\|\mathrm{Log}(T_i^{-1}T_{i+1})-\Delta t\,[v_i,\,0,\,\omega_i]^\top\big\|^2 \\
+ w_{c}\sum_{i=1}^{N}\max\!\big(0,\ \epsilon-d(\mathbf p_i)\big)^2
+ w_{l}\sum_{i}\|h(u_i)\|^2
+ w_{s}\sum_{i=0}^{N-2}\|u_{i+1}-u_i\|^2 \\
+ w_{e}\sum_{i}\|u_i\|^2
+ w_{b}\big(\|\mathrm{Log}(T_s^{-1}T_0)\|^2+\|\mathbf p_N-\mathbf p_g\|^2\big)\Big]
\end{multline}

Weights were configured as $w_d=2000$, $w_c=60$, $w_l=60$, $w_s=2$, $w_e=0.05$, and $w_b=10^4$. The collision margin $\epsilon$ is $0.45$ m (comprising a 0.3 m robot radius and 0.15 m clearance), and $d$ is a 0.1 m grid signed distance field (SDF) of the obstacles. The control penalty $h$ acts as a hinge on the velocity limits $v\in[0,2]$ m/s and $|\omega|\le 2$ rad/s, and lateral slip is strictly prevented by the zero in the twist vector $[v,0,\omega]^\top$.
\section{Divergence Estimation Challenges and Regularization Ablation}
\label{sec:div_ablation}
\begin{figure}[htbp]
    \centering
    \includegraphics[width=\linewidth]{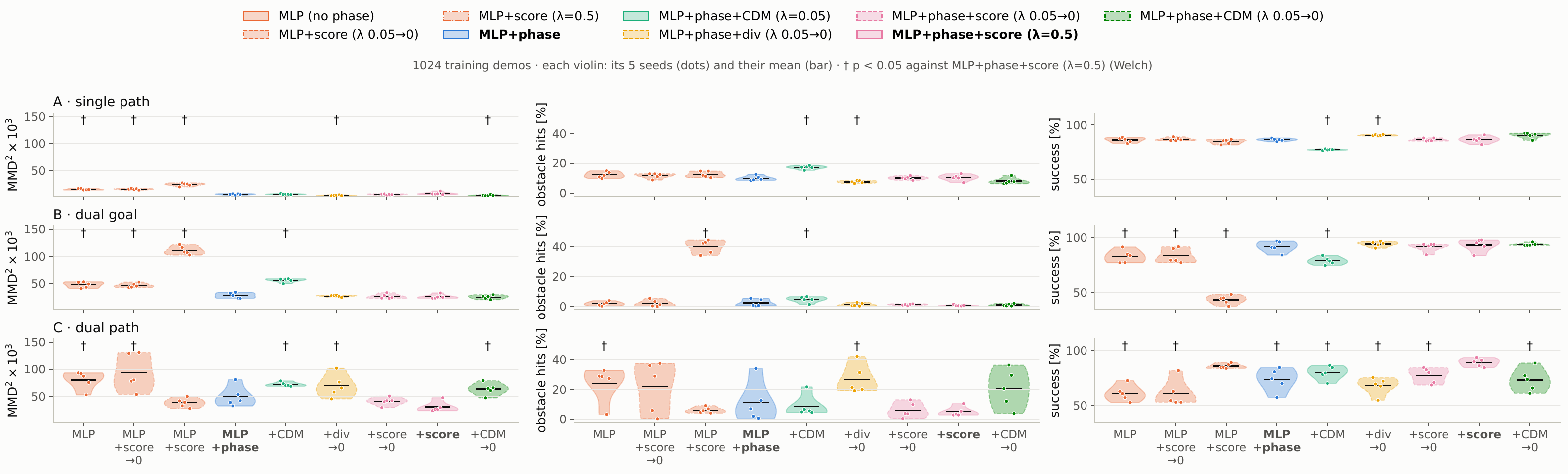}
    \caption{\textbf{Regularizer ablation} on the three navigation scenarios (1024 training demonstrations, 5 seeds per variant; $\dagger$ marks $p<0.05$ against MLP+phase+score, $\lambda=0.5$, Welch over seeds). Score-based regularizers are the only ones that improve performance significantly; divergence-based regularizers are neutral or significantly hurt performance. Labels such as $\lambda\ 0.05\to0$ denote a weight annealed to zero over training.}
    \label{fig:divergence_ablation}
\end{figure}

We found that divergence-based regularization hurt model performance rather than improving it, while score-based regularization significantly improved it (Fig.~\ref{fig:divergence_ablation}).
We theorize this is because divergence is difficult to compute from sparse training data, especially on higher dimensional manifolds like SE(2) and SE(3). 
\citet{huang_improving_2025} regularize flow matching with conditional divergence matching (CDM), which penalizes the mismatch between the divergence of the conditional target flow and that of the learned field, together with a score-alignment term. Their target divergence is available in closed form, which is not the case for demonstration data. In our ablations, we tested three versions of this loss:
\begin{equation}
\mathcal L = \mathcal L_{\mathrm{BC}} + \lambda\,\mathcal{L}_{reg},\quad \mathcal{L}_{reg} \in\{\mathbb E|e_{div}+e_{score}|\ (\text{CDM}),\ \mathbb E|e_{div}|\ (\text{div}),\ \mathbb E|e_{score}|\ (\text{score})\}
\end{equation}
where $e_{div} = \widehat{\nabla\!\cdot \mathbf{u}}_\rho(\mathbf{x}_\rho)-\nabla\!\cdot \pi_\phi(\mathbf{x}_\rho,\rho)$, with $\widehat{\nabla\!\cdot \mathbf{u}}_\rho$ the kNN estimate of the demonstrations' divergence described below, and $e_{score} = \big(\mathbf{u}_\rho-\pi_\phi(\mathbf{x}_\rho,\rho)\big)\cdot\nabla_{\mathbf{x}}\log\hat p_\rho(\mathbf{x}_\rho)$ is the integrand of Eq.~\ref{eq:score_loss_again} (the units align without rescaling: twists are in m/s and rad/s, divergence in 1/s, and the score in 1/m and 1/rad).

\begin{figure}[htbp]
    \centering
    \includegraphics[width=\linewidth]{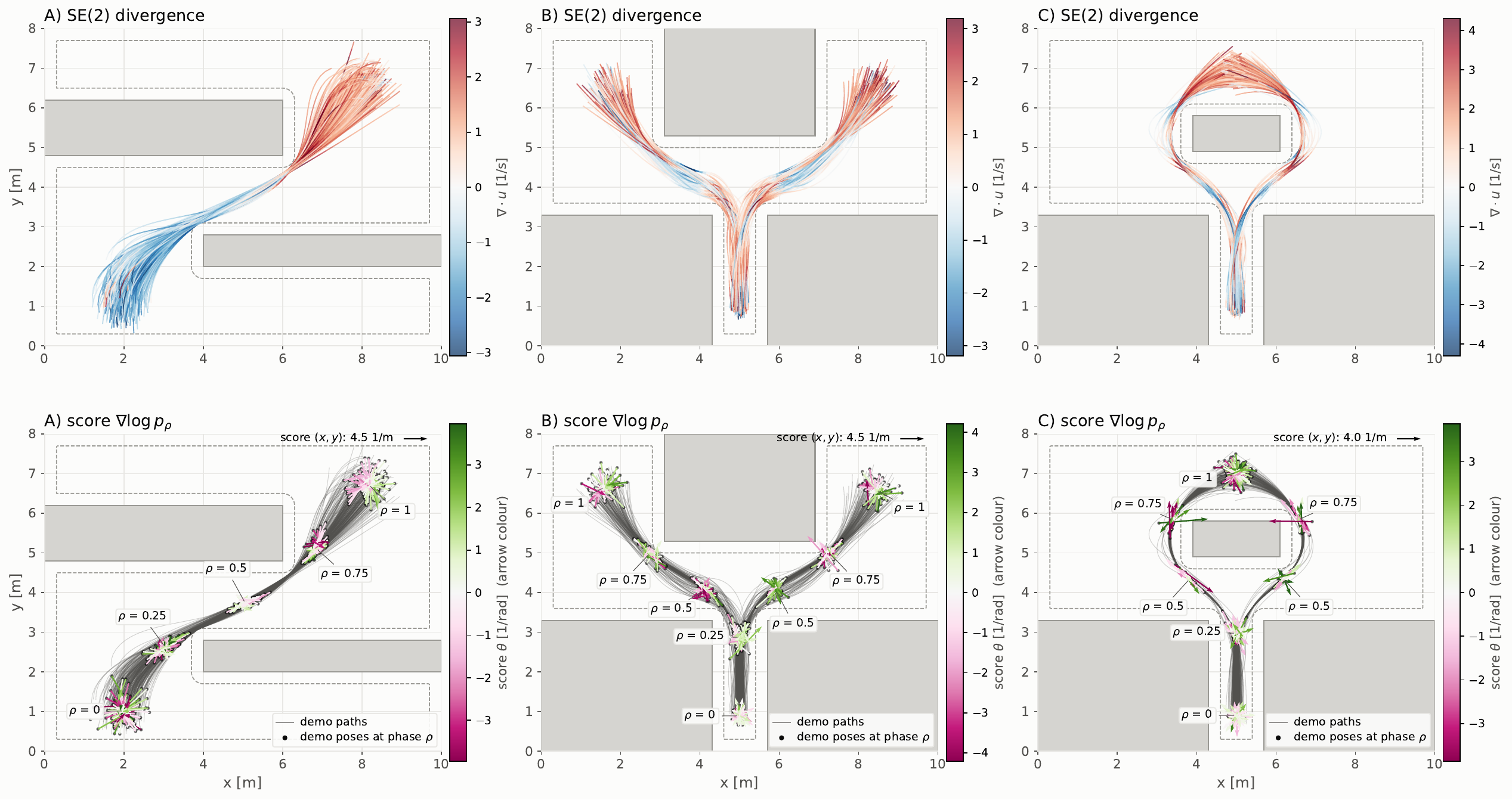}
    \caption{Estimated SE(2) divergence (top; kNN, $k=16$) and kernel score (bottom; Gaussian KDE, $h=0.2$) of the robot navigation demonstrations for scenarios A, B, and C, illustrating how the flow and density evolve over phase.}
    \label{fig:nav_score}
\end{figure}

\begin{figure}[htbp]
    \centering
    \includegraphics[width=\linewidth]{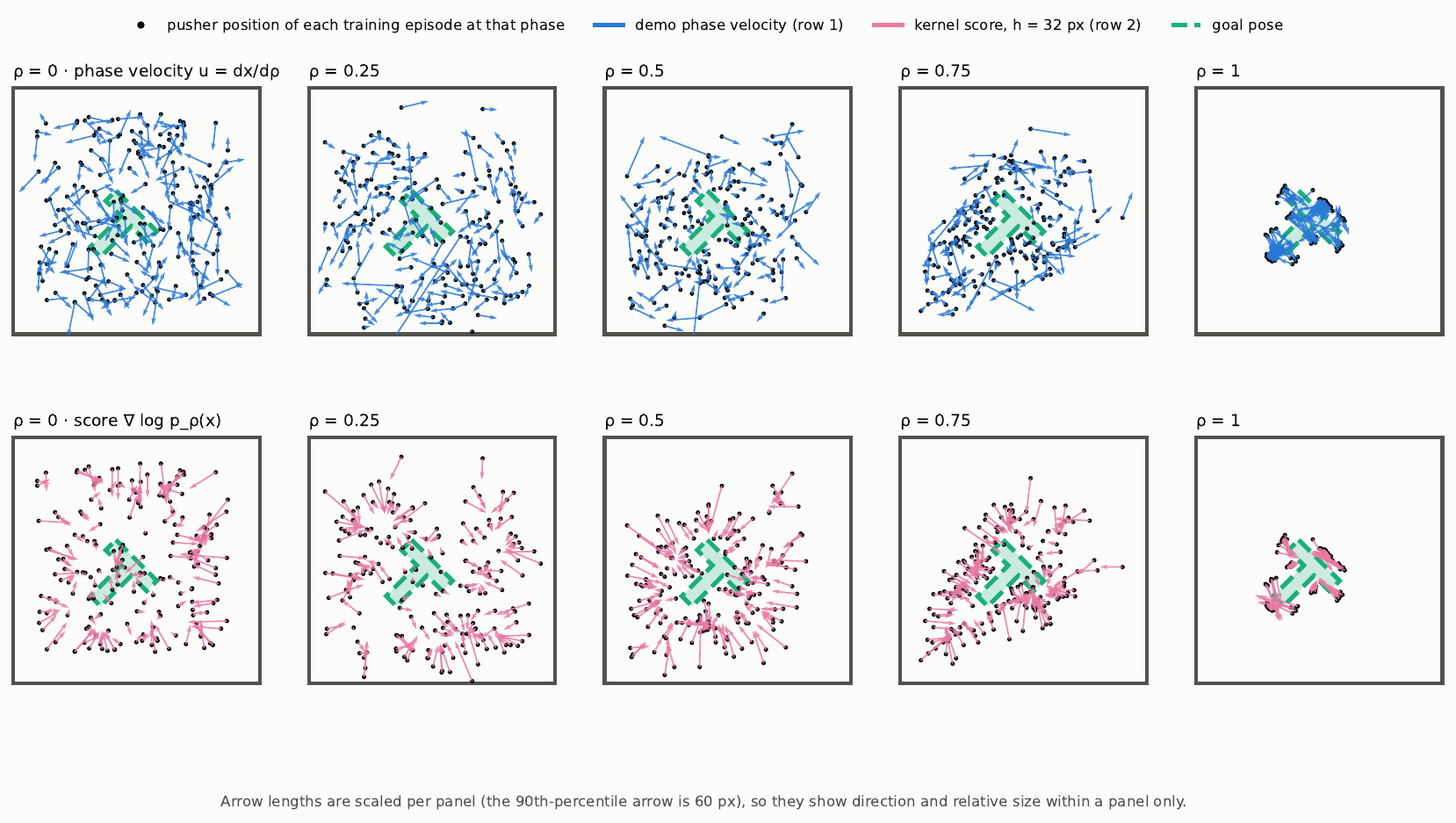}
    \caption{Demonstration phase velocities and corresponding kernel scores for the Push-T dataset. Snapshots at distinct temporal phases ($\rho \in \{0, 0.25, 0.5, 0.75, 1\}$) show the local modes of the spatial pusher distribution converging toward the final goal pose.}
    \label{fig:pusht_score}
\end{figure}

The demonstration data clearly shows that the score (Figs.~\ref{fig:nav_score} and \ref{fig:pusht_score}) and the divergence (Fig.~\ref{fig:nav_score}) evolve over phase. While accurately estimating these quantities improves flow matching performance \cite{huang_improving_2025}, obtaining an unbiased divergence estimate—which measures the rate of particle expansion and contraction in the flow field \cite{batchelor_introduction_2000}—proved challenging.

For the \textbf{\textit{demonstration data}}, we locally approximated divergence by tracking the distance $r_k$ to the 16th nearest neighbor (kNN) among all demonstrations at the same phase step. Distances were measured using a left-invariant $SE(2)$ metric, defined as $d=|\mathrm{Log}(T_a^{-1}T_b)|$ at 1 m/rad. Empirically, this kNN approach significantly outperformed a fixed-bandwidth Kernel Density Estimator (KDE) by avoiding the attenuation of narrow distributions. We estimated the log-volume derivative as $\nabla\cdot u \approx D\,\tfrac{d}{dt}\log r_k$ (with $D=3$), computing the derivative via a Savitzky–Golay filter \cite{savitzky_smoothing_1964}. The filter used a 9-sample (1.35 s) window and a 2nd-order polynomial, evaluated at $dt=0.15$ s to match the planner's 6.67 Hz control step. For the demonstration score, the Gaussian KDE bandwidth was set to $h=0.2$, calculated in each pose's body tangent space.

Conversely, for the \textbf{\textit{policy divergence}}, $\nabla\cdot \pi_\phi(\mathbf{x}_\rho, \rho)$, we avoided stochastic trace estimators \cite{grathwohl_ffjord_2018,hutchinson_stochastic_1989} altogether.
We efficiently computed the exact trace using reverse-mode vector-Jacobian products, summing the partial derivatives $\cos\theta\,\partial_x v + \sin\theta\,\partial_y v + \partial_\theta\omega$ evaluated at a zero perturbation $T\,\mathrm{Exp}(\epsilon)$.

Both the \textbf{\textit{kNN and KDE divergence estimators}} derive from the continuity equation \cite{batchelor_introduction_2000}. Along any particle trajectory $x_t$ in a flow $u$, the divergence equals the negative rate of change of the log-density: $\nabla\!\cdot u(x_t,t) = -\tfrac{d}{dt}\log p(x_t,t)$. We compare two density estimates evaluated across demonstrations at the same phase step, using a left-invariant SE(2) metric ($d(T_a,T_b)=\|\mathrm{Log}(T_a^{-1}T_b)\|$, at 1\,m/rad):

\begin{itemize}
  \item \textbf{KDE}: A fixed-bandwidth Gaussian kernel density estimate \cite{parzen_estimation_1962} (leave-one-out), yielding $\widehat{\nabla\!\cdot u} = -\tfrac{d}{dt}\log\hat p_h$.
  \item \textbf{kNN}: The $k$-nearest-neighbor density \cite{loftsgaarden_nonparametric_1965} $\hat p \propto k/(M r_k^{D})$, where $r_k$ is the distance to the $k$-th neighbor and $D=3$. This yields $\widehat{\nabla\!\cdot u} = D\,\tfrac{d}{dt}\log r_k$.
\end{itemize}

Both apply the same Savitzky--Golay derivative \cite{savitzky_smoothing_1964} (window 9, order 2), isolating the density estimator as the sole variable.

\textbf{Synthetic flows of known divergence.}
To assess accuracy against ground truth, we generate SE(2) particle flows that are linear in exponential coordinates: $T_i(t) = c\,\mathrm{Exp}(\xi_i(t))$ with $\xi_i(t) = e^{Rt}\xi_i(0)$, where $R=\mathrm{diag}(r_x,r_y,r_\theta)$. The divergence of this flow is exactly $\mathrm{tr}\,R$ at every particle and time, neglecting a minor $O(\theta^2/12)$ Haar-measure correction \cite{chirikjian_stochastic_2011}. We use $M=1024$ particles with initial spreads $(0.3\,\mathrm{m},\,0.3\,\mathrm{m},\,0.15\,\mathrm{rad})$, matching the start distribution of scenario A.

\begin{figure}[htbp]
  \centering
  \includegraphics[width=\textwidth]{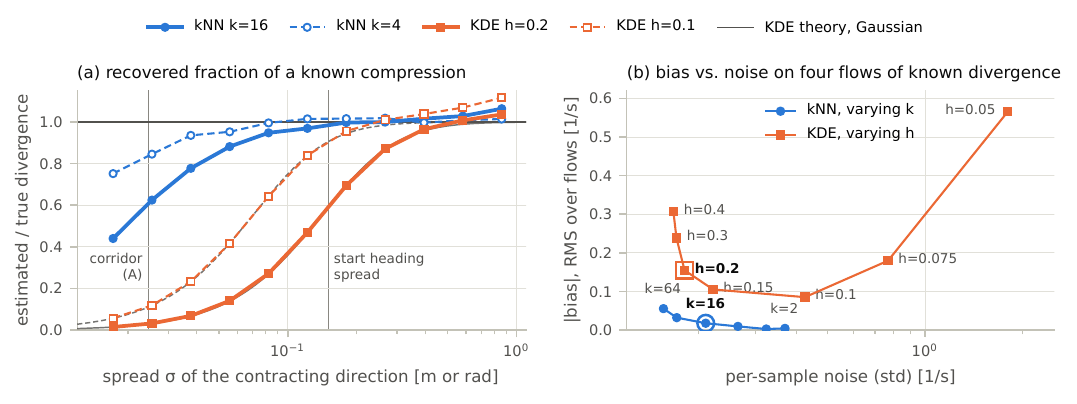}
  \caption{\textbf{Divergence estimators on synthetic SE(2) flows of known divergence.}
  (a) Fraction of a known compression recovered, against the spread of the contracting
  direction. Gray lines show the closed-form attenuation of a Gaussian KDE; vertical lines
  mark scenario A's narrowest corridor and its start-heading spread.
  (b) RMS bias over four flows against per-sample noise, sweeping $k$ (kNN) and $h$ (KDE);
  the circled points are the settings shown in (a) and in Fig.~\ref{fig:div_datasets}.}
  \label{fig:div_bias}
\end{figure}

Fig.~\ref{fig:div_bias}(a) tracks a single contracting direction against its spread $\sigma$. A fixed-bandwidth KDE mathematically attenuates the signal; for a Gaussian marginal, it recovers only a fraction $(1+2u^2)/(1+u^2)^2$ of the true divergence, where $u=h/\sigma$. Our measured KDE curves perfectly match this closed-form attenuation. This shrinkage severely impacts our data: at scenario A's narrowest point (minor-axis spread $0.025$\,m, at $\rho=0.64$), KDE with $h=0.2$ captures just 3\% of the true compression. Conversely, kNN adapts its length scale to local sample spacing. With $k=16$, kNN recovers 61\% at this narrowest point and reaches 95\% by $\sigma=0.08$\,m (the start spread of scenarios B and C, where KDE $h=0.2$ only recovers 26\%).

Fig.~\ref{fig:div_bias}(b) plots root-mean-square bias against per-sample noise over four flow types: isotropic expansion ($+1.2$\,s$^{-1}$), $y$-compression ($-0.4$), heading compression ($-0.4$), and area-preserving strain ($0$). Every $k\in\{2,\dots,64\}$ yields a bias below $0.06$\,s$^{-1}$, where increasing $k$ smoothly trades slight bias for lower noise. KDE cannot match this: its lowest bias ($0.085$\,s$^{-1}$ at $h=0.1$) suffers twice the noise of kNN at $k=16$. At $h=0.2$, KDE bias jumps to $0.155$\,s$^{-1}$ versus kNN's $0.018$\,s$^{-1}$ for similar noise levels. Bias is a critical flaw for a regression target: while zero-mean noise averages out over a minibatch, bias permanently shifts the target.

We select $k=16$ as the optimal balance. Smaller values ($k=4$) reduce attenuation but increase per-sample noise by 50\% ($0.32$ vs.\ $0.21$\,s$^{-1}$). Furthermore, $k$ must remain well below the per-mode demonstration count so that neighbors belong to the same mode; with $n=1024$ demonstrations (512 per mode in B and C), $k=16$ is far below that limit.

\begin{figure}[htbp]
  \centering
  \includegraphics[width=0.8\textwidth]{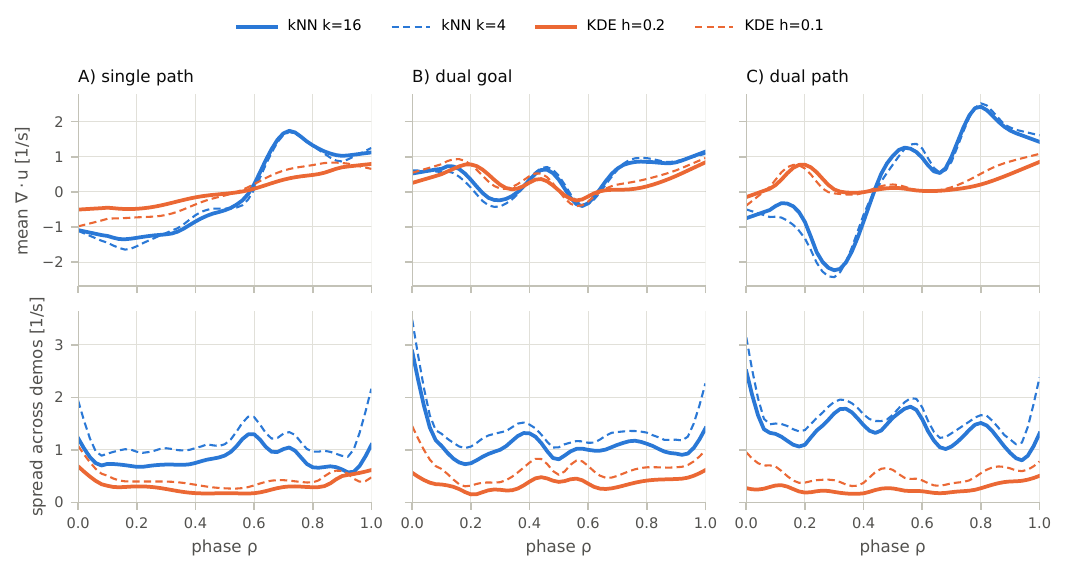}
  \caption{\textbf{Divergence estimators on the navigation demonstrations.} Top: mean
  demonstration divergence over phase (per-mode means, averaged). Bottom: spread across
  demonstrations within a mode. KDE estimates are flattened toward zero wherever the
  demonstration distribution is narrower than the kernel, most visibly in B and C.}
  \label{fig:div_datasets}
\end{figure}

\textbf{Estimates on the navigation datasets.}
Fig.~\ref{fig:div_datasets} confirms these behaviors on the navigation datasets. The top row tracks mean divergence over phase, while the bottom row shows the spread across demonstrations within a mode. Both kNN settings agree closely, whereas KDE estimates artificially flatten toward zero. 

This attenuation is most severe in scenarios B and C, where the initial distribution ($0.08$\,m, $0.05$\,rad) is much narrower than the KDE kernel. In scenario C ($\rho=0.3$), kNN detects a strong compression ($-2.2$\,s$^{-1}$) that KDE $h=0.2$ almost entirely misses ($+0.07$\,s$^{-1}$). At $\rho=0.2$, the estimators even disagree on sign ($-0.86$ vs.\ $+0.77$\,s$^{-1}$). KDE's artificially small spread across demonstrations reflects this shrinkage toward zero, not statistical precision. Relying on the synthetic ground-truth benchmark, we confidently adopt kNN ($k=16$) for all divergence targets.

Even with the lower-bias kNN targets, divergence regularization failed to improve model performance and often degraded it. The main difference between our divergence regularization, which fails, and that of \citet{huang_improving_2025}, which succeeds, is how the target is obtained (kNN estimation versus a closed-form expression), so we hypothesize that the per-sample noise of the estimated targets degrades the supervisory signal enough to hurt performance. We therefore regularize our models with the score term only, which significantly improved performance (Fig.~\ref{fig:divergence_ablation}).
\section{Policy, Task, and Normalization Details}
\label{sec:policy_details}
\textbf{Overview:}
For \textbf{\textit{robot navigation}}, we evaluate a 134K-parameter version of our MLP policy on three scenarios: A) single start, single goal, single path, B) single start, dual goal, dual path, and C) single start, single goal, dual path (Fig.~\ref{fig:qualitative_nav}). The policy maps an augmented state (including phase) to a body twist, strictly satisfying non-holonomic kinematic constraints. Collision-free demonstrations were generated using Theseus \cite{pineda2022theseus}. During rollouts, phase came from the linear clock of Sec.~\ref{sec:methods}. We simulated real-world execution by holding controls constant over integration steps and clamping outputs to the planner's operational bounds. Planner details are in App.~\ref{sec:planner_details}. 

For \textbf{\textit{Push-T}}, we evaluate four policies trained on the human demonstrations of \citet{chi_diffusion_2024}: two MLPs, MLP small (0.79M params) and MLP-med wide (1.78M), and two Phaseformers, TF-med wide (1.79M) and TF-large (3.42M). Each is trained as four variants that toggle the phase input and the score regularizer (phase + score, phase, score, neither). The policies map the joint object-effector state and, in the phase variants, the current phase to the effector's \emph{phase velocity}; the MLPs take phase as an input and the Phaseformers inject it via AdaLN. Phase comes from an MLP estimator whose size depends on the policy. See below for network, estimator, normalization, and control details.

\textbf{Robot Navigation:}
Demonstration trajectories consist of $N = 50$ steps with a time step of $\Delta t = 0.15$ s, yielding a 7.5 s horizon. The policy network is a $3 \times 256$ SiLU MLP (133,634 parameters). The input is formulated as $[(x-c_x)/s_x,\ (y-c_y)/s_y,\ \cos\theta,\ \sin\theta,\ 2\rho-1]$. Positions are normalized to $[-1,1]$ using a fixed affine map based on a $10\times8$ m workspace center $(c_x,c_y)=(5,4)$ m and half-extents $(s_x,s_y)=(5,4)$ m. Because this scaling is tied to the physical workspace, it remains consistent across all scenarios and seeds. Heading is parameterized as $(\cos\theta,\sin\theta)$ to avoid discontinuities at $\theta=\pm\pi$. The network outputs $[v,\omega]$ remain unscaled in m/s and rad/s, allowing the policy divergence $\nabla\!\cdot \pi_\phi$ to be evaluated directly in $\mathrm{s}^{-1}$ to match the divergence targets of App.~\ref{sec:div_ablation}.

\textbf{Push-T:}
Demonstrations consist of Diffusion Policy's 206 human Push-T episodes \cite{chi_diffusion_2024} (25,650 steps recorded at 10 Hz, $\Delta t = 0.1$ s; episode lengths 49--246 steps, median 123), split 90/10 into 185 training and 21 held-out episodes. The state comprises the end-effector $\mathbf{x}_{ee}=[x_{ee}~y_{ee}]$ and the object $\mathbf{x}_{obj} = [x_{obj}~y_{obj}~\theta_{obj}]$, min-max normalized over the training set, with $\theta_{obj}$ passed as $[\cos\theta_{obj}~\sin\theta_{obj}]$. 

The MLP backbones are SiLU networks with four hidden layers taking the concatenated input $[\mathbf{x}_{obj}~\mathbf{x}_{ee}~2\rho-1]$: $4 \times 512$ for MLP small (793,090 parameters) and $4 \times 768$ for MLP-med wide (1,779,458).
The Phaseformer backbones have width 180 and four heads, with two blocks for TF-med wide (1,791,002 parameters) and four for TF-large (3,416,762). Each block applies self-attention, cross-attention, and a feed-forward layer, each preceded by an AdaLN layer whose shift, scale, and gate come from a sinusoidal embedding of $\rho$ (Fig.~\ref{fig:big_picture}). $\mathbf{x}_{ee}$ and $\mathbf{x}_{obj}$ are embedded as separate tokens that a single learned query reads via cross-attention, and an AdaLN-modulated linear decoder maps the query to the action. MLP-med wide and TF-med wide are parameter-matched, so comparing them isolates the backbone. The phase-free variants drop $2\rho-1$ from the MLP input and drive the Phaseformer's AdaLN with a constant embedding; parameter counts above are for the phase variants.

Both networks are trained via MSE against the demonstrations' forward difference $\mathbf{u}_k = (L-1)(\mathbf{x}_{ee,k+1} - \mathbf{x}_{ee,k})$ for an episode of $L$ steps, i.e.\ the pusher's phase velocity with $\rho_k = k/(L-1)$. During rollouts, the commanded displacement is executed through the inverse of the environment's PD controller and clipped to the simulator's $[0,512]^2$ limits; App.~\ref{sec:training_details} gives the phase increment and integration step.

\textbf{Phase estimator.} $\text{MLP}_{\text{TP}}$ is a ReLU MLP with a sigmoid output trained with an MSE loss to predict each demonstration's normalized phase from the current state and the episode's initial block pose, one estimator per policy seed. We use three sizes: $2\times512$ (0.27M parameters) for MLP small, $3\times512$ (0.53M) for MLP-med wide, and $3\times724$ (1.06M) for both Phaseformers. MLP small keeps the original $2\times512$ estimator; each larger policy uses the size, among $2\times512$, $2\times724$, $3\times512$ and $3\times724$, under which its phase + score variant scored highest in closed loop. All sizes are trained identically. The estimator's cost is included in the reported latency of every variant that uses phase; the phase-free variants run without it. We fit it on all demonstrations, including the validation episodes. The estimator is a way to give the policy a task-progress signal, not a claim that the phase regressor generalizes, so we let it fit the demonstrations closely. Every policy is evaluated in closed-loop simulator rollouts, not against held-out demonstrations.

\begin{table}[htbp]
\centering
\caption{Push-T policies in Fig.~\ref{fig:inference_pareto} and their phase estimators. Parameter counts are for the phase variants; the phase-free variants run without an estimator. Each $\text{MLP}_{\text{TP}}$ is a ReLU MLP with a sigmoid output, and the Phaseformers use four attention heads.}
\label{tab:pusht_models}
\small
\begin{tabular}{@{}llrlr@{}}
\toprule
Model & Backbone & Params & $\text{MLP}_{\text{TP}}$ & Params \\
\midrule
MLP small    & $4\times512$ SiLU MLP            & 793{,}090     & $2\times512$ & 268{,}801 \\
MLP-med wide & $4\times768$ SiLU MLP            & 1{,}779{,}458 & $3\times512$ & 531{,}457 \\
TF-med wide  & Phaseformer, width 180, 2 blocks & 1{,}791{,}002 & $3\times724$ & 1{,}058{,}489 \\
TF-large     & Phaseformer, width 180, 4 blocks & 3{,}416{,}762 & $3\times724$ & 1{,}058{,}489 \\
\bottomrule
\end{tabular}
\end{table}
\section{Training Details}
\label{sec:training_details}
\textbf{Robot Navigation:}
We train for 20{,}000 steps using Adam (no weight decay) with minibatches of 2048 samples drawn uniformly with replacement, cosine-annealing the learning rate from $10^{-3}$ to $10^{-5}$. The regularizer weight is fixed at $\lambda=0.5$. Final weights are evaluated directly without checkpoint selection.

Rollouts are performed from 1024 held-out start poses. MMD is computed using a Gaussian kernel ($\sigma=0.3$) on $[x,\,y,\,\cos\theta,\,\sin\theta]$ across all $N+1$ steps. Collisions are registered if the exact interpolated arc between steps breaches the 0.3\,m robot radius against obstacles or boundaries. A success is recorded if a collision-free rollout terminates within $3\sigma_g$ of a goal mean. Methods are compared against MLP+phase+score ($\lambda=0.5$) using Welch's $t$-test across seeds ($p<0.05$).

\textbf{Push-T:}
We follow Diffusion Policy's low-dimensional Push-T recipe \cite{chi_diffusion_2024} rather than the navigation step budget: 500 epochs over the 185 training episodes (23{,}034 windows, 90 minibatches of 256 per epoch, 45{,}000 steps) with AdamW ($\text{lr}=10^{-4}$, $\beta=(0.95,\,0.999)$, $\epsilon=10^{-8}$, weight decay $10^{-6}$), a cosine schedule with 500 warmup steps stepped every minibatch, and an exponential moving average of the weights (power 0.75, maximum decay 0.9999) updated every step. The regularizer weight is held constant at $\lambda = 2.5$ with a kernel bandwidth of $32$\,px; the score is precomputed once per training row as the kernel score of the training episodes' pusher positions at that row's phase on a 128-point phase grid. 
Both were selected on the validation loss of MLP small over $\lambda \in \{0.5,\,2.5,\,10\}$, anneal fraction $\in \{0.5,\,1\}$ and bandwidth $\in \{16,\,32,\,64\}$\,px, and $\lambda = 2.5$ was confirmed by a rollout sweep over $\lambda \in \{0.5,\,2.5,\,5,\,10,\,25\}$ on a smaller Phaseformer (two blocks of width 128, 0.91M parameters). The larger backbones reuse these settings without retuning. Unlike the navigation task, the evaluated weights are the EMA model at the lowest EMA validation loss; the validation loss is the phase-velocity MSE alone, so every variant is selected on the same quantity. Each variant is trained for 10 seeds.

Rollouts follow Diffusion Policy's test protocol: 50 environments per seed (seeds 100000--100049), at most 300 steps each, giving 500 episodes per variant. 
The oracle phase is unavailable at test time, so $\rho$ comes from the phase estimator (App.~\ref{sec:policy_details}): $\rho_t = \min\{1,\ \max(\rho_{t-1} + \varepsilon,\, \text{MLP}_{\text{TP}}(\mathcal{O}_t))\}$ with minimum increment $\varepsilon = 1/245$ (one step of the longest demonstration), while the integration step is held at the median demonstration's $\Delta\rho = 1/(L_{\text{med}} - 1)$, $L_{\text{med}} = 123$.
The commanded displacement $\mathbf{u}\,\Delta\rho$ is executed through the inverse of the environment's PD controller ($k_p = 100$, $k_v = 20$) and clipped to the simulator's $[0,512]^2$ action space. We report the episode score $\max_t \mathrm{clip}(\text{coverage}_t / 0.95,\, 0,\, 1)$, the success rate (final goal coverage above 0.95, an IoU of about 0.90 against the goal pose), and the terminal position and orientation error of the block averaged within a seed. 
Methods are compared against TF-med wide's phase + score variant using Welch's $t$-test across seeds ($p<0.05$).

\begin{figure}[htbp]
    \centering
    \includegraphics[width=\linewidth]{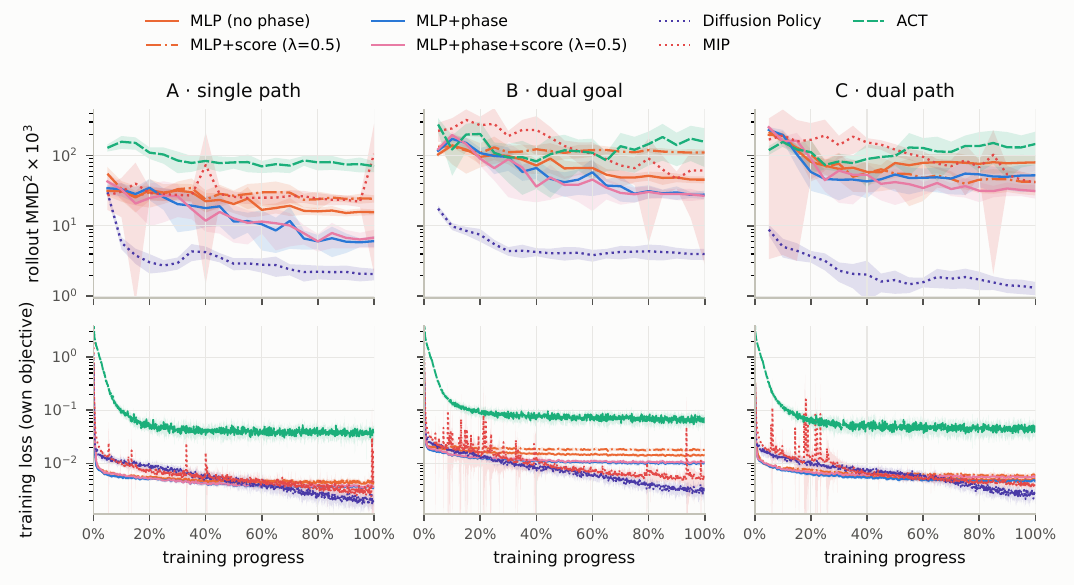}
    \caption{\textbf{Robot Navigation Training:} $n = 1024$ demonstrations, mean over 10 seeds (band: $\pm 1$ s.d.). \textbf{Top}: squared MMD of the 1024 held-out rollouts against the held-out demonstrations, at the 20 evaluation points of each run's schedule. Log scale on both rows. \textbf{Bottom}: each model's own training objective: the variants' velocity MSE (the regression term alone, without the regularizer), Diffusion Policy denoising MSE, MIP regression MSE, ACT L1 + 10 KL. The four objectives are in different units and are not comparable by height; only their shape is. The variants train for 20k steps and the generative baselines for 100k, so both axes are the fraction of each model's own budget; the twenty evaluation points fall at the same fractions either way.}
    \label{fig:nav_training}
\end{figure}

\begin{figure}[htbp]
    \centering
    \includegraphics[width=\linewidth]{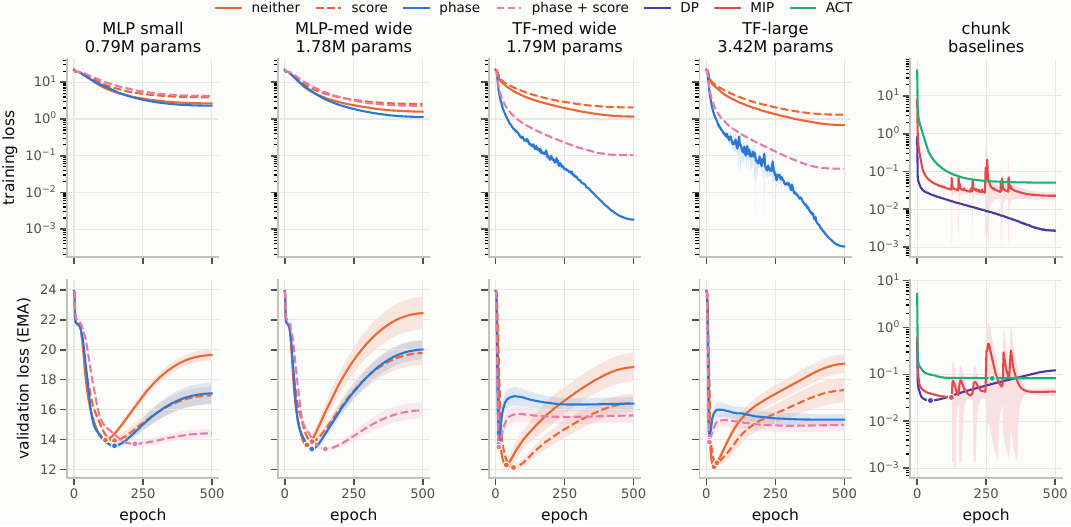}
    \caption{\textbf{Push-T Training:} Push-T, 500 epochs of Diffusion Policy's low-dimensional recipe, mean over 10 seeds (band: $\pm 1$ s.d.). \textbf{Top}: training loss. For the eight policy variants this is the phase-velocity MSE alone, so a score variant is comparable with the variant whose network it shares; for the chunk baselines it is their own objective (DP's denoising MSE, MIP's regression MSE, ACT's L1 + 10 KL), which is neither the variants' nor each other's. \textbf{Bottom}: the EMA model's validation loss, the quantity every variant's checkpoint is selected on; the dot marks the selected epoch. The training row is log scale, as is the baselines' validation panel; the variants' validation loss is linear. The two backbone columns share their axes, so an variant and its transformer twin are read straight across; the baselines keep their own.}
    \label{fig:pust_training}
\end{figure}

\textbf{Training Results:} 
The training and evaluation losses as well as model selection epochs for robot navigation and for Push-T are shown in Figs.~\ref{fig:nav_training} and~\ref{fig:pust_training}, respectively.

\section{Additional Results}
\label{sec:add_results}

\begin{figure}[htbp]
    \centering
    \includegraphics[width=\linewidth]{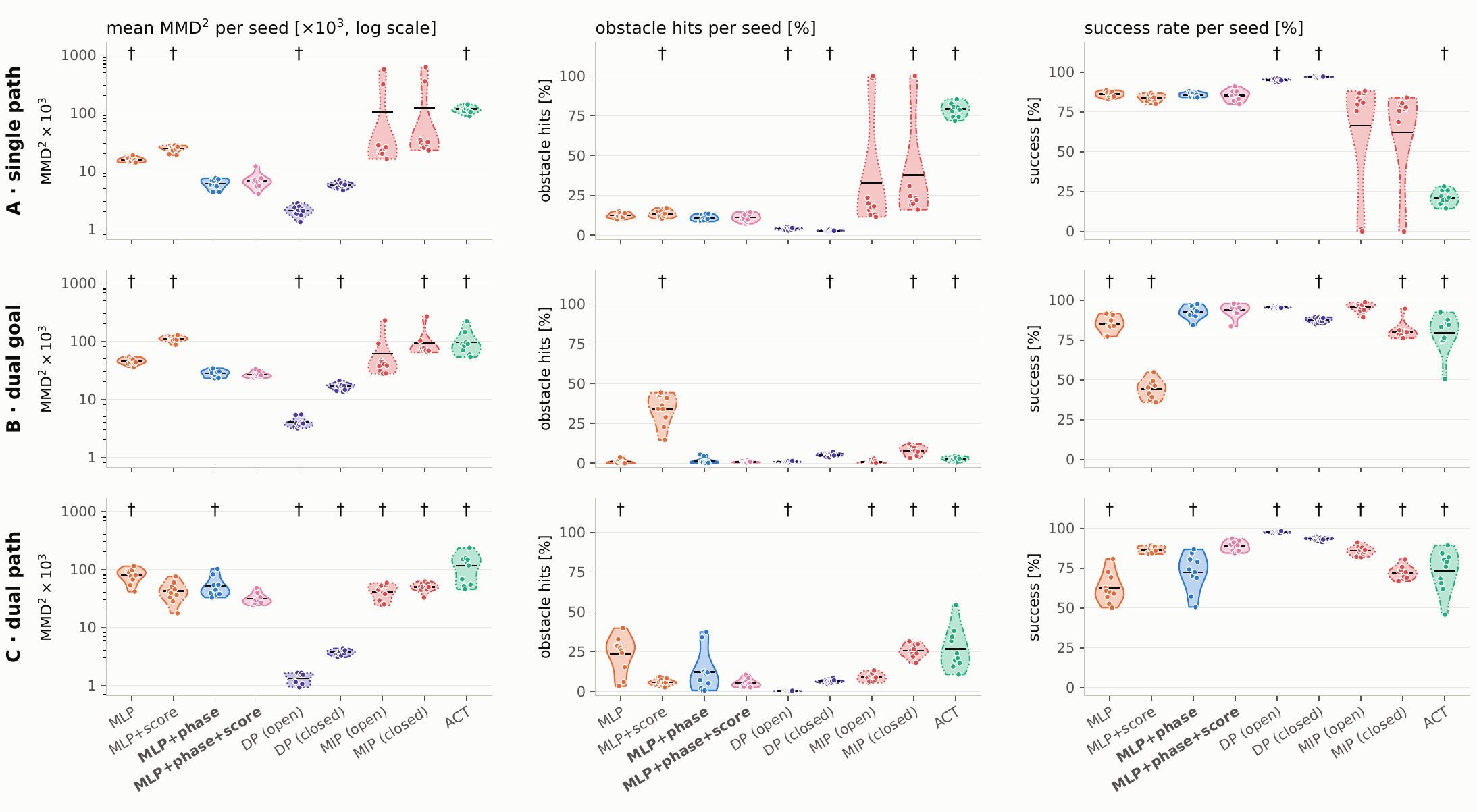}
    \caption{\textbf{Robot Navigation Model Performance} measured by MMD$^2$, \% obstacle hits, and \% success. 1024 training demos; each violin shows the model's 10 seeds (dots) and their mean (bar). Regularizer variants: $\lambda = 0.5$ held constant. The DP and MIP run open loop, as trained, and closed loop (temporal ensembling). ACT runs closed loop with temporal ensembling. $\dagger$ marks $p < 0.05$ against MLP+phase+score ($\lambda$=0.5) (Welch over seeds).}
    \label{fig:robonav_violin_results}
\end{figure}

Figure~\ref{fig:robonav_violin_results} shows more evaluations of the robot navigation task, specifically the MMD$^2$, \% obstacle hits, and \% success of the deterministic MLP policies compared to the stochastic baselines.

\end{document}